\documentclass[10pt,journal,letterpaper]{IEEEtran}
\usepackage[T1]{fontenc}
\usepackage[nocompress]{cite}
\usepackage{amsmath,amssymb}
\usepackage{url}
\usepackage{multirow}
\usepackage{caption}
\usepackage{hyperref}
\hypersetup{hidelinks}
\hypersetup{
  pdftitle={Unsupervised Discovery of Kinematics-Regularized Action Abstractions for Robotic Manipulation},
  pdfsubject={arXiv preprint},
  pdfkeywords={robot learning, learning from demonstration, skill discovery, mixture of experts, robotic manipulation}
}
\usepackage{graphicx}
\begin{document}
\title{%
  {\fontsize{22}{26}\selectfont
  Unsupervised Discovery of Kinematics-Regularized Action Abstractions for Robotic Manipulation}%
}
\author{Weiyuan~Liu$^{1,2,\star}$,
Zhexi~Wen$^{2,\dagger}$,
Zhi~Hou$^{2}$,
Bing~Han$^{1}$,
Zelin~Nie$^{1}$,
Zhibin~Zhao$^{1,\S}$,
and~Xuefeng~Chen$^{1}$%
\thanks{$^{1}$School of Mechanical Engineering, Xi'an Jiaotong University.}%
\thanks{$^{2}$ACE Robotics.}%
\thanks{$^{\star}$Work completed during an internship at ACE Robotics.}%
\thanks{$^{\dagger}$Project lead.}%
\thanks{$^{\S}$Corresponding author: Zhibin Zhao (e-mail: \href{mailto:zhaozhibin@xjtu.edu.cn}{zhaozhibin@xjtu.edu.cn}); Xuefeng Chen (e-mail: \href{mailto:chenxf@xjtu.edu.cn}{chenxf@xjtu.edu.cn})}%
}
\maketitle

\begin{abstract}
Robots can perform increasingly diverse manipulation tasks, yet bridging short action chunks and  whole processes for long-horizon execution remains challenging. In this work, we propose a variational framework for the unsupervised discovery of action abstractions from unsegmented demonstrations. Our central insight is that an effective action abstraction should capture a manipulation segment that is both learnable by the action policy and consistent in its local kinematic process. To realize this, we jointly infer variable-length skill segments and assignments by coupling action reconstruction with shared motion templates. These discovered abstractions in turn supervise specialized action experts and a causal router, enabling adaptive, coherent skill execution across long horizons. On RoboTwin, our method discovers four reusable skills---each parameterized by a 65M-parameter MLP expert---achieving a 90.7\% average success rate. Real-robot evaluations across four tasks further yield a 79.5\% mean success rate, outperforming $\pi_{0.5}$ by 14.5 percentage points while enabling multi-stage towel manipulation and few-shot cross-task adaptation. Our work's homepage is available at: \url{https://xiaolanliu.github.io/Discovery-of-Action-Abstraction/}

\end{abstract}


\section{Introduction}
\label{sec:introduction}
\IEEEPARstart{V}{ision}-language-action (VLA) models, world models, and LLM-driven robotic agents have substantially advanced robotic manipulation through stronger perceptual grounding~\cite{pi0,zhang2026omniverifierm1}, predictive planning~\cite{vjepa2}, and task-level reasoning~\cite{saycan}. Regardless of their high-level decision-making paradigms, policies that map observations directly to continuous control still need to translate task objectives into executable robot actions. As task diversity scales, however, the underlying kinematic and contact patterns become increasingly heterogeneous across tasks, exhibiting variations in approach directions, orientation profiles, and multi-arm coordination. Forcing a single shared action head to represent these conflicting local motion modes within a monolithic parameterization induces severe representation interference, creating a fundamental bottleneck for scaling generalist manipulation policies.

\begin{figure}[t]
    \centering
    \includegraphics[width=\linewidth]{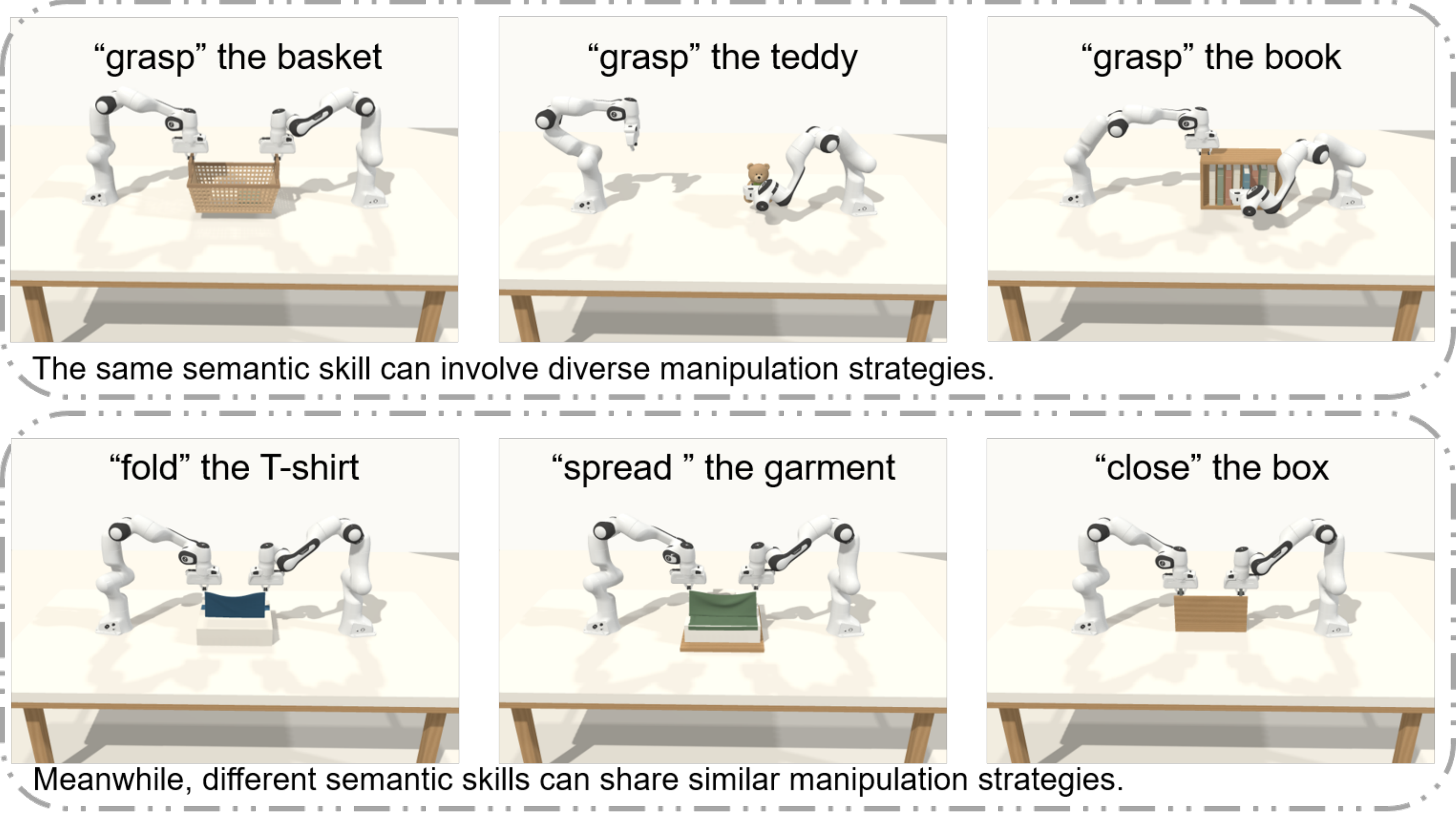}
    \caption{Non-unique mapping between semantic skills and manipulation strategies: one semantic skill maps to diverse manipulation strategies (top), while different skills may share similar manipulation strategies (bottom).
    }
    \label{fig:semantic_motion_mapping}
\end{figure}

Existing hierarchical manipulation frameworks typically mitigate this complexity by decomposing long-horizon tasks into sequences of semantically defined skills, such as grasping, transporting, and placing~\cite{taco,skillnet}. While semantic labels provide a natural interface for high-level task planning, a decomposition meaningful for symbolic reasoning does not necessarily align with the control requirements for an action expert to learn. For instance, grasping a rigid block, grasping a deformable fabric, and grasping an object in a confined space share the same semantic label yet demand fundamentally distinct approach trajectories and coordination strategies. Conversely, semantically distinct operations---such as wiping a surface and sliding a flat object--often share similar local kinematic patterns (Fig.~\ref{fig:semantic_motion_mapping}). Semantic taxonomies alone therefore induce a misaligned partition of robot behaviors: they may group kinematically incompatible motions under a single label while splitting dynamically similar motions across distinct categories.

Such a misaligned partition directly undermines the trade-off between cross-task data sharing and policy specialization. Consolidating kinematically compatible segments within a shared action expert promotes positive transfer and sample efficiency, whereas forcing a single expert to fit conflicting motion dynamics induces gradient interference and multi-modal strategy ambiguity---yielding Pareto-dominated policies~\cite{ma_bc} and degraded execution fidelity~\cite{geometric_entropy}. Mixture-of-Experts (MoE) architectures mitigate this tension by routing heterogeneous behaviors to specialized sub-policies, shifting the core bottleneck to how demonstrations are partitioned across experts. To bypass the pitfalls of semantic labels, recent work such as KinRT~\cite{kinrt} supervises expert routing via offline kinematic clustering. However, assigning fixed-horizon action chunks to static clusters arbitrarily fragments continuous manipulation primitives and disregards whether the resulting partitions form learnable behaviors for an observation-conditioned policy. Consequently, an effective intermediate abstraction should be discovered directly from demonstrations by jointly identifying which behavioral primitives are required and where each occurrence begins and ends~\cite{liu2026vidforensicsm1}.

To this end, we formulate our unsupervised skill discovery process as a variational inference problem that couples skill segmentation with action policy learnability. Rather than relying on heuristic pre-segmentation or semantic annotations, our framework infers skill identities and variable-length temporal boundaries by optimizing two complementary criteria: (i) \emph{policy-conditioned action reconstruction}, which measures whether a capacity-bounded, observation-conditioned action expert can accurately predict the executed actions of a candidate segment; and (ii) \emph{progress-aligned kinematic regularization}, which encourages structural consistency across occurrences of the same skill via shared, phase-normalized motion templates---capturing invariant local trajectory evolution even when absolute workspace coordinates vary across scenes.

Crucially, deployment requires causal skill selection without access to future observations, whereas offline discovery can leverage full demonstration trajectories to resolve boundary ambiguity. Our variational objective bridges this asymmetry through an evidence lower bound (ELBO) that balances expected action log-likelihood against a KL divergence penalty aligning the non-causal offline skill posterior with a causal routing prior. During offline discovery, initial assignments are regularized by shared kinematic templates and a temporal continuity prior. These inferred assignments then supervise both the specialized action experts and a memory-equipped causal router that integrates proprioceptive states, vision--language features, and observation history for online execution. Furthermore, an iterative refinement stage updates posterior skill assignments as the action experts improve, co-adapting skill boundaries with policy capability.

We evaluate our framework across two simulation benchmarks, RoboTwin and RoboDojo, as well as challenging long-horizon real-robot manipulation tasks. Across both benchmarks, our method automatically discovers a compact set of reusable skills---four on RoboTwin and five on RoboDojo---each parameterized by a 65M-parameter MLP action expert. Powered by these abstractions, our policy outperforms other baselines on RoboTwin and  RoboDojo with 12.68 overall score, reaching 16.17\% success (24.30 score) on Long-Horizon tasks. In real-world deployments, these discovered abstractions enable reliable execution of multi-stage tasks such as bimanual towel spreading, folding, and placement, while supporting few-shot compositional adaptation to unseen tasks including package stowing and tabletop tidying.

The main contributions of this work are summarized as follows:
\begin{itemize}
    \item We propose an unsupervised skill discovery framework that extracts variable-length action abstractions from unsegmented demonstrations by coupling policy-conditioned action reconstruction with progress-aligned kinematic template regularization.
    \item We formulate a unified variational objective (ELBO) that aligns a non-causal offline skill posterior with a causal history-aware router, enabling iterative co-adaptation between skill segmentation and specialized expert learning.
    \item We validate our framework across simulation and real-world benchmarks, achieving a 90.7\% average success rate on RoboTwin  and a 79.5\% mean success rate across four real-robot tasks, while reaching 68\% success on multi-stage towel arrangement and enabling few-shot compositional generalization to new tasks.
\end{itemize}

\section{Related Work}
\label{sec:related_work}
\subsection{Skills for Long-Horizon Manipulation}
\label{sec:related_skills}

Long-horizon manipulation is commonly addressed through temporal abstraction, where reusable skills are coordinated to accomplish multi-stage objectives. One line of work learns goal-conditioned policies, latent motor plans, or skill priors from demonstrations and interaction data, providing reusable behaviors for downstream task learning and execution~\cite{relay_policy,play_lmp,spirl}. Other approaches impose structure through task sketches, intermediate language descriptions of motion, or skill hierarchies that capture mechanical and semantic relationships, connecting task-level organization with continuous action generation~\cite{taco,rth,skillnet,shi2026atomic}. Building on such behavioral abstractions, language-model-based planners select and compose available skills using affordance estimates, environmental feedback, or structured scene representations, supporting grounded planning and adaptation during extended execution~\cite{saycan,inner_monologue,sayplan}. These methods differ in supervision, skill granularity, and planning mechanisms, but collectively demonstrate the importance of both acquiring reusable behaviors and coordinating their deployment. Nevertheless, proficiency in individual skills does not necessarily translate into reliable compositional reuse, as highlighted by ATOM-Bench~\cite{atom_bench}. This distinction motivates examining the behavioral units assigned to action experts alongside the mechanisms used to compose them. We complement these approaches by learning subtask abstractions according to action reconstruction and shared ordered motion structure, and connecting the resulting specialization to causal expert selection during execution.

\subsection{Mixtures of Experts in Vision-Language-Action Models}
\label{sec:related_moe}

Mixture-of-experts (MoE) architectures introduce conditional specialization into robotic policies. Existing VLA models distribute computation through layer selection, token routing, and spatially informed processing~\cite{mole_vla,fedvla,moe_3d}, or introduce sparse experts within action-generation modules~\cite{adamoe,smolvla_moe}. Related diffusion-policy research improves action generation through expert denoisers and variational distillation~\cite{mode,vdd}. Beyond computational efficiency, MoE-DP and emergent-skill studies demonstrate behaviorally meaningful specialization without prescribed task decomposition~\cite{moedp,emergent_moe}. Other methods structure expert allocation using skill hierarchies, execution phases, and arm roles~\cite{skillnet,pamae,dialogvla}, while SMP promotes temporally consistent reuse through an orthogonal skill basis and sticky routing~\cite{smp}. MoIRA coordinates separately trained policies through instruction-based routing~\cite{moira}. Our method combines progress-aligned action templates with reconstruction to emphasize shared process structure and expert learnability, while posterior refinement adapts assignments as expert capabilities evolve.

\begin{figure*}[!t]
    \centering
    \includegraphics[width=\textwidth]{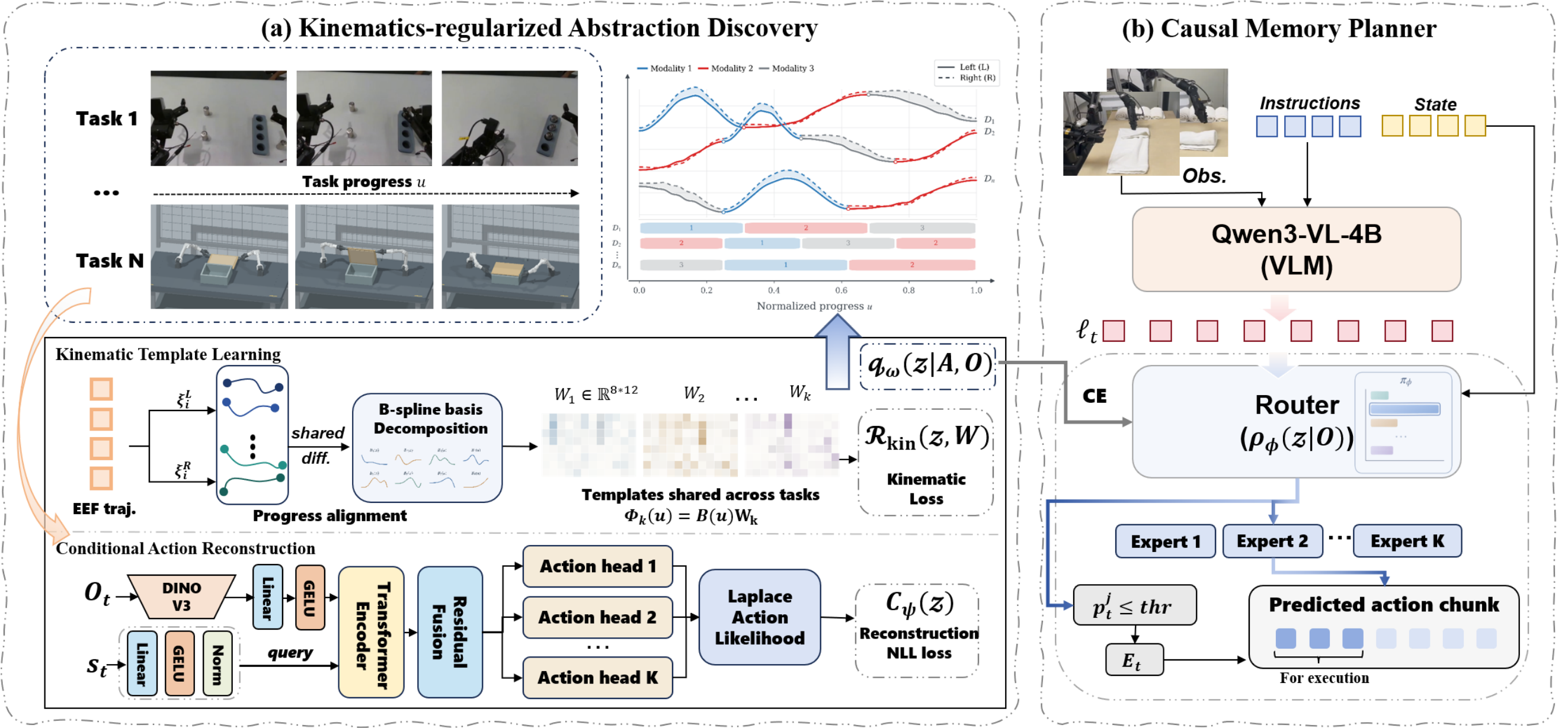}
    \caption{Overview of our framework.
    (a) Kinematics-regularized abstraction discovery decomposes demonstrations into reusable skills.
    (b) Causal memory routing selects skill-conditioned
    experts and adapts the execution step.}
    \label{fig:robomodality_overview}
\end{figure*}

\subsection{Unsupervised Skill Discovery from Demonstrations}
\label{sec:related_discovery}

Unsupervised skill discovery extracts reusable behaviors from unsegmented trajectories without manual subtask labels. Early approaches identify recurring dynamical regimes and transition structure as a basis for skill segmentation and grounded task representations~\cite{niekum_grounded,tsc}, while DDO and DDCO infer option policies and termination conditions directly from demonstrations~\cite{ddo,ddco}. For visual manipulation, BUDS and LOTUS use hierarchical clustering to identify recurring segments and organize reusable skill libraries~\cite{buds,lotus}; UVD detects phase changes in pretrained visual representations to recover subgoals for policy learning~\cite{uvd}. Generative approaches, including CompILE and SKID RAW, jointly infer boundaries and latent skills through sequence reconstruction~\cite{compile,skid_raw}. Complementary compression-based methods extract reusable temporal structure through description-length regularization, action-token merging, or grammar induction~\cite{love,prise,hisd}. These approaches establish several routes from unstructured data to temporal abstractions. However, when segmentation or clustering is determined before downstream policy learning, similarity in the discovery representation need not imply that the assigned actions can be consistently reconstructed by a shared expert. This motivates linking skill assignment to the policies that must realize it. We jointly learn identities and boundaries through shared ordered action templates.

\section{Method}
\subsection{Problem Formulation}
\label{sec:problem_formulation}

A mixture-of-experts policy represents robotic behaviors through a mixture of conditional action models. At decision time $t$, let $o_t$ denote the current observation and task context, including robot state $s_t$ and the task instruction, and let $a_t$ denote the corresponding demonstrated action chunk. We introduce a latent expert index $z_t$ to specify which conditional action model is used at that decision. The resulting policy combines a  routing distribution $\pi_\phi$ with action experts $p_\theta$:
\begin{equation}
p_{\theta,\phi}(a_t\mid o_{\leq t})
=
\sum_k
\pi_\phi(k\mid o_{\leq t})
p_\theta(a_t\mid o_t,k).
\label{eq:modality_conditioned_policy}
\end{equation}
The router determines which expert to invoke from the observation history, and the selected expert generates actions conditioned on the current observation.

Let $O=\{o_t\}_{t=1}^{T}$, $A=\{a_t\}_{t=1}^{T}$, and $z=\{z_t\}_{t=1}^{T}$ denote the corresponding sequences. The routing distributions define a causal sequence prior
$\rho_\phi(z\mid O)=\prod_{t=1}^{T}\pi_\phi(z_t\mid o_{\leq t})$,
giving the conditional model
\begin{equation}
\begin{aligned}
p_{\theta,\phi}(A,z\mid O)
&=\rho_\phi(z\mid O)
\prod_{t=1}^{T}p_\theta(a_t\mid o_t,z_t),\\
p_{\theta,\phi}(A\mid O)
&=\sum_z p_{\theta,\phi}(A,z\mid O).
\end{aligned}
\label{eq:conditional_action_model}
\end{equation}
During training, demonstrated actions provide evidence about which expert can best explain each prefix. We represent this offline allocation by a variational distribution $q_\omega(z\mid A,O)$, while the causal prior makes the allocation predictable from information available during execution.

Conditional action likelihood alone may admit different expert allocations with comparable reconstruction errors. To ground specialization in reusable motion structure, we define an \emph{action abstraction} as a class of behaviors that share an ordered kinematic pattern and can be represented by a common action expert. This allows processes from different tasks to share an expert. We encourage this structure through a nonnegative kinematic reconstruction cost $\mathcal R_{\mathrm{kin}}(z;W)$, where $W$ parameterizes skill-specific motion templates shared across demonstration segments. The learning objective is the negative evidence lower bound (ELBO)~\cite{variational_inference} augmented with this regularizer:
\begin{equation}
\begin{aligned}
\mathcal L_\lambda
={}&-\mathbb E_{q_\omega}\!
\left[
\sum_{t=1}^{T}
\log p_\theta(a_t\mid o_t,z_t)
\right]\\
&+\mathrm{KL}\!\left(
q_\omega(z\mid A,O)
\,\Vert\,
\rho_\phi(z\mid O)
\right)\\
&+\lambda\mathbb E_{q_\omega}\!
\left[\mathcal R_{\mathrm{kin}}(z;W)\right],
\qquad \lambda\geq0.
\end{aligned}
\label{eq:training_loss}
\end{equation}
Minimizing $\mathcal L_\lambda$ encourages assignments that jointly support action reconstruction, causal expert selection, and consistent ordered motion. Since the kinematic cost is nonnegative, $-\mathcal L_\lambda$ remains a lower bound on $\log p_{\theta,\phi}(A\mid O)$.

Fig.~\ref{fig:robomodality_overview} provides an overview of our method. We apply this variational construction in two stages. Initial discovery replaces $p_\theta$ and $\rho_\phi$ with a discovery predictor $p_\psi$ and a fixed temporal-continuity prior $\rho_0$, and learns the allocation with kinematic regularization. The resulting structure initializes the execution experts and causal router. Subsequent refinement uses $\mathcal L_0$, allowing their learned capabilities to revise the allocation through posterior updates.

\subsection{Kinematics-Regularized Skill Abstraction Discovery}
\label{sec:modality_discovery}

Initial discovery organizes demonstrations into coherent learning problems for the experts. Action reconstruction evaluates whether behaviors can share a conditional predictor, while a shared motion template captures ordered structure recurring across task contexts. We learn both models together with the allocation, treating skill identities and temporal boundaries as latent variables.

\subsubsection{Progress-aligned motion structure}

Comparing motion processes requires preserving direction, ordering, and bimanual coordination while reducing sensitivity to execution location and rate. For a candidate segment $S=[b,e)$, we express end-effector poses in a fixed frame centered at the initial midpoint of the two arms, with axes parallel to the robot base. Let $\bar T_i^h$ denote the resulting pose obtained through forward kinematics, where $i$ indexes control steps and $h\in\{L,R\}$ identifies the arm. Using the standard rigid-body logarithm map, we construct
\begin{equation}
\begin{aligned}
\xi_i^h
&=\operatorname{Log}\!\left(
\bar T_{i+1}^h(\bar T_i^h)^{-1}
\right)^\vee,\\
y_i
&=\frac{1}{\sqrt{2}}
\begin{bmatrix}
D(\xi_i^L+\xi_i^R)\\
D(\xi_i^R-\xi_i^L)
\end{bmatrix}
\in\mathbb R^{12},
\end{aligned}
\label{eq:bimanual_motion_representation}
\end{equation}
where $D$ is a shared scaling matrix balancing rotational and translational contributions.

Similar processes may unfold at different rates. We therefore align them by accumulated geometric motion. With $\delta_i=\|y_i\|_2$ and
$L_S=\sum_{i\in S}\delta_i$, define
\begin{equation}
u_i=
\frac{\sum_{j=b}^{i-1}\delta_j+\delta_i/2}{L_S},
\qquad
\nu_i=\frac{y_i}{\delta_i}.
\label{eq:geometric_progress}
\end{equation}
The coordinate $u_i$ preserves the ordering of motion changes, while $\nu_i$ describes their direction and coordination. We set $\nu_i=0$ for zero-motion increments.

\subsubsection{Learning shared motion templates}
Each skill abstraction $k$ shares a low-capacity motion template $\Phi_{k}(u)=B(u)W_{k}$, where $B(u)\in\mathbb{R}^{1\times 8}$ consists of eight B-spline basis functions and $W_{k}\in\mathbb{R}^{8\times 12}$ contains learned coefficients. This representation provides a compact parameterization of progress-aligned motion, capturing ordered multi-phase trajectory evolution across demonstrations while preventing overfitting to trajectory-level noise. Whereas the template encourages cross-demonstration kinematic regularity, the conditional predictor $p_{\psi}(a_{t}\mid o_{t},k)$ captures how that motion pattern is instantiated under specific observations. The template cost is
\begin{equation}
\begin{aligned}
G_{W}(S,k) &= |S|\sum_{i\in S}\frac{\delta_{i}}{L_{S}}\|\nu_{i}-B(u_{i})W_{k}\|_{2}^{2}, \\
\mathcal{R}_{\mathrm{kin}}(z;W) &= \sum_{(S,k)\in \mathrm{seg}(z)}G_{W}(S,k),
\end{aligned}
\end{equation}
where $\mathrm{seg}(z)$ denotes the labeled segments along path $z$. Weighting by $\delta_{i}/L_{S}$ evaluates directional consistency along normalized progress, while scaling by segment duration $|S|$ keeps $G_{W}(S,k)$ commensurate with the frame-accumulated action negative log-likelihood $C_{\psi}(S,k)$ to avoid bias toward paths. Stationary segments incur zero  cost.

Templates acquire structural grounding through shared reconstruction: segments governed by compatible motion processes jointly shape a template, which reciprocally provides structural evidence for assigning similar segments to the same abstraction. Under minimum-duration constraints and segment-level joint inference, the overall objective balances action reconstruction, kinematic consistency, and the temporal-continuity prior $\rho_{0}(z)$ to promote temporally coherent segmentation. The resulting sustained segments organize conditional expert learning and support coherent closed-loop skill composition via history-aware causal routing.

\subsubsection{Joint inference of identities and boundaries}

Let $C_\psi(S,k)$ denote the cumulative negative log-likelihood of the demonstrated action prefixes in segment $S$ under $p_\psi(a_t\mid o_t,k)$, and define $C_\psi(z)=\sum_{(S,k)\in\operatorname{seg}(z)}C_\psi(S,k)$. To cast action regression into a probabilistic inference framework, we adopt a factorized Laplace likelihood centered at the predicted action prefix over normalized actions with a fixed scale shared across skills. Consequently, $C_\psi(S,k)$ is equivalent to the $L_1$ reconstruction loss up to positive scaling and an additive constant; this linear residual penalty mitigates the influence of large reconstruction errors while ensuring that cross-skill comparisons reflect prediction accuracy.

Given a normalized temporal-continuity prior $\rho_0(z)$ over admissible segmentation paths, holding the predictors and templates fixed yields the variational posterior
\begin{equation}
q_\omega(z\mid A,O)
\propto \rho_0(z)\exp\!\left[
-C_\psi(z)
-\lambda\mathcal R_{\mathrm{kin}}(z;W)
\right].
\label{eq:discovery_posterior}
\end{equation}
Temporal boundaries mark transitions between consecutive segments assigned to distinct skills and are inferred jointly with skill identities by evaluating candidate paths under~\eqref{eq:discovery_posterior}. Each segment contributes both its conditional action reconstruction cost and its kinematic discrepancy. Because the local reference frame and normalized  progress are defined relative to each segment, relocating a boundary alters the action processes evaluated by the templates. Boundary placement therefore reflects the joint explanatory quality of adjacent segments, while $\rho_0(z)$ penalizes unsupported fragmentation.

We compute the exact segmental posterior via forward-backward inference, obtaining segment responsibilities $r_\omega(S,k)$ over admissible intervals. Holding $q_\omega$ fixed, the KL divergence term is independent of $(\psi,W)$, and we update the action predictors and shared templates via:
\begin{equation}
\min_{\psi,W}\quad
\sum_{S,k}r_\omega(S,k)
\left[
C_\psi(S,k)+\lambda G_W(S,k)
\right].
\label{eq:discovery_model_update}
\end{equation}

To discover skill abstractions without manual segmentation, we initialize $K_{\max}$ candidates by fitting each template $\Phi_k(u)=B(u)W_k$ via $G_W(S,k)$ minimization on a distinct non-stationary interval across the demonstrations, alongside independently initialized predictors $p_\psi(a_t\mid o_t,k)$. Alternating posterior inference~\eqref{eq:discovery_posterior} and responsibility-weighted updates~\eqref{eq:discovery_model_update} induces competitive specialization: candidates receive gradients weighted by their joint action-and-kinematic responsibilities, allowing under-utilized modes to lose support rather than forcing all candidates to remain active. Upon convergence, Viterbi decoding extracts the MAP path under admissible duration constraints and $\rho_0(z)$---inferring variable segment counts, including single-skill demonstrations---and retains $K \le K_{\max}$ active skills whose segments initialize both the execution experts $p_\theta(a_t\mid o_t,k)$ and causal router $\pi_\phi(k\mid o_{\le t})$.

\subsection{Abstraction-Conditioned Execution with Causal Memory}
\label{sec:causal_memory_routing}

The discovered allocation becomes executable through conditional action experts and a causal mechanism for invoking them. The experts capture local control relationships, while shared memory provides the context needed to compose them over time.

\subsubsection{Abstraction-conditioned action experts}

We associate each discovered skill with an action expert
$p_\theta(a_t\mid o_t,k)$.
The execution experts use the same fixed-scale Laplace likelihood as the discovery predictor.
The initial skill path organizes demonstration prefixes into expert-specific training sets. Each expert learns to reconstruct its assigned actions conditioned on the current observation, with all experts sharing the vision--language representation. Related behaviors from different tasks can therefore contribute to the same conditional mapping, while robot configuration and visual context determine its concrete action output.

\subsubsection{State-query attention and shared memory}

Expert selection requires understanding both the current situation and how it was reached. We use attention~\cite{attention} with robot state $s_t$ as the query to the current vision--language information, extracting context relevant to the robot's configuration. A shared GRU~\cite{gru} incorporates this context and the current state into a summary of preceding observations:
\begin{equation}
\begin{gathered}
c_t
=\operatorname{CausalAttn}(s_t,o_t),\\
h_t
=\operatorname{GRU}
\bigl(\operatorname{Fuse}(s_t,c_t),h_{t-1}\bigr),\\
\pi_\phi(k\mid o_{\leq t})
=\operatorname{Softmax}_k\bigl(g_\phi(h_t)\bigr).
\end{gathered}
\label{eq:causal_memory_router}
\end{equation}
Current context describes the immediate situation, while memory helps distinguish similar observations reached through different task histories. Each new decision observation updates the memory once. Memory is retained across expert switches and reset at the start of an episode, allowing successive experts to operate within a continuous task history.

The router initially learns to predict the decoded offline allocation from causal observations. This gives the experts and router a common starting organization before posterior refinement.

\subsubsection{Adaptive closed-loop execution}

At each decision point, we select
$\widehat z_t=\arg\max_k\pi_\phi(k\mid o_{\leq t})$
and denote its routing support by
$p_t=\pi_\phi(\widehat z_t\mid o_{\leq t})$.
The selected expert predicts an $H$-step action sequence. To adapt the commitment before observing again, we accumulate the initial support into a score and determine the execution length:
\begin{equation}
\begin{aligned}
\mathcal S_t(j)
&=p_t^j,\\
E_t
&=\operatorname{clip}_{[E_{\min},H]}
\left(
\left\lceil
\frac{\eta}{-\log p_t}
\right\rceil
\right).
\end{aligned}
\label{eq:adaptive_execution_prefix}
\end{equation}
Here $\eta>0$ is a negative-log support budget. Before clipping, the length is the first positive integer satisfying
$\mathcal S_t(j)\leq e^{-\eta}$;
for $p_t=1$, we set $E_t=H$.
Higher support permits longer execution, whereas lower support advances the next observation.

The robot executes the first $E_t$ actions, obtains a new observation, updates the shared memory, and selects an expert again. Memory and routing support remain fixed within each executed prefix. Expert choice and execution duration thus use the same causal context to compose local action mappings through repeated observation and control.

\subsection{Posterior-Driven Iterative Refinement}
\label{sec:posterior_refinement}

Skill abstraction allocation determines the demonstrations from which each expert acquires its control capabilities, while these capabilities provide evidence for improving the allocation. We therefore revisit assignments as experts specialize, allowing demonstration organization and conditional action models to be refined together. This alternating update follows the expectation--maximization principle~\cite{em}. Following kinematic initialization, refinement uses the action objective $\mathcal L_0$ in~\eqref{eq:training_loss}.

\subsubsection{Offline posterior update (E-step)}

At iteration $r$, we fix the expert and router parameters
$(\theta^{(r)},\phi^{(r)})$ and update the offline posterior. Under the factorized causal prior, the responsibility at each decision point satisfies
\begin{equation}
\begin{aligned}
q_\omega^{(r)}(z_t=k\mid A,O)
\propto{}&
\pi_{\phi^{(r)}}(k\mid o_{\leq t})\\
&\times p_{\theta^{(r)}}(a_t\mid o_t,k),
\end{aligned}
\label{eq:execution_model_posterior}
\end{equation}
with normalization over $k$. The likelihood measures how well an expert explains the demonstrated prefix, while the prior reflects support for invoking it from causal history. Together, they revise assignments according to learned action capabilities and execution context.

The offline posterior uses demonstrated actions for this reassessment. Online selection instead uses $\pi_\phi$ from Section~\ref{sec:causal_memory_routing}, conditioned only on available observations.

\subsubsection{Expert and router updates (M-step)}

Holding the posterior fixed, we update the experts and router to obtain
$\theta^{(r+1)}$ and $\phi^{(r+1)}$ using
\begin{equation}
\begin{aligned}
\min_\theta\quad&
-\sum_{t,k}q_\omega^{(r)}(z_t=k)
\log p_\theta(a_t\mid o_t,k),\\
\min_\phi\quad&
-\sum_{t,k}q_\omega^{(r)}(z_t=k)
\log\pi_\phi(k\mid o_{\leq t}),
\end{aligned}
\label{eq:posterior_weighted_updates}
\end{equation}
where conditioning on $(A,O)$ is omitted from the posterior marginals for brevity. Each expert learns from prefixes in proportion to its revised responsibility. The router predicts the same allocation through cross-entropy. Both updates follow from $\mathcal L_0$, since posterior entropy is constant when $q_\omega^{(r)}$ is fixed.

The updated likelihoods and routing prior determine
$q_\omega^{(r+1)}$. Repeating these steps allows expert capabilities to reshape the training allocation, while the revised allocation guides further specialization and causal routing.

\section{Experiments}
\label{sec:experiments}
We evaluate our method on standard simulation benchmarks (Section~\ref{sec:simulation_benchmarks}) and real-robot tasks involving long-horizon manipulation (Section~\ref{sec:real_robot_experiments}). We then evaluate few-shot cross-task adaptation (Section~\ref{sec:few_shot_experiments}). Ablations assess the contributions of individual components (Section~\ref{sec:ablation}), while specialization analyses examine whether the skills correspond to distinct expert capabilities (Section~\ref{sec:mode_specialization}).

\subsection{Simulation Experiments}
\label{sec:simulation_benchmarks}

\begin{table}[t]
\centering
\caption{Success rates (\%) on RoboTwin. The average is computed from the two conditions and rounded to one decimal place.}
\label{tab:robotwin_results}
\footnotesize
\setlength{\arrayrulewidth}{0.6pt}
\begin{tabular*}{\columnwidth}{@{\extracolsep{\fill}}lrrr@{}}
\hline
Method & Clean & Random & Average\\
\hline
Qwen-OFT & 86.52 & 86.24 & 86.4\\
X-VLA & 72.90 & 72.80 & 72.9\\
$\pi_{0.5}$ & 82.70 & 76.80 & 79.8\\
Motus & 88.70 & 87.00 & 87.9\\
StarVLA-OFT & 88.20 & 88.30 & 88.3\\
\textbf{Ours} & \textbf{91.04} & \textbf{90.38} & \textbf{90.7}\\
\hline
\end{tabular*}
\end{table}

\noindent\textbf{Benchmarks and protocol.}
We test on RoboTwin~\cite{robotwin2} and RoboDojo~\cite{robodojo} to examine whether organizing demonstrations into coherent behavioral structures supports diverse manipulation and temporally coordinated execution. RoboTwin assesses coverage of heterogeneous motions across 50 bimanual tasks. RoboDojo provides a broader capability-level assessment through 42 tasks spanning Generalization, Precision, Long-Horizon, Memory, and Open.

Training and evaluation follow the official benchmark protocols. RoboTwin's public Aloha-AgileX release provides 50 clean and 500 domain-randomized demonstrations per task. We evaluate each task over 100 rollouts under each of the Clean and Randomized conditions and average the two mean task success rates. RoboDojo uses 3,500 training demonstrations and reports both an official score measuring partial task progress and a success rate measuring complete task execution.

\noindent\textbf{Policy setup and comparisons.}
We pair a Qwen3-VL-4B backbone~\cite{qwen3vl} with MLP action experts to test whether coherent demonstration organization can support competitive execution with simple action models. On RoboTwin, training uses 8 NVIDIA A800 GPUs and a batch size of 512, with 60k steps for skill abstraction discovery followed by 100k steps for multi-expert policy learning. On RoboDojo, we train the action policy for 40k steps. Comparisons on these two benchmarks include X-VLA~\cite{xvla}, $\pi_{0.5}$~\cite{pi05}, StarVLA-OFT~\cite{starvla,oft}, and Motus~\cite{motus}, together with Qwen-OFT~\cite{qwen3vl} on RoboTwin.  RoboDojo further includes imitation policies and more WAMs (Table~\ref{tab:robodojo_results}).

\begin{table*}[t]
\centering
\caption{Simulation performance on RoboDojo. Entries report score / success rate (\%); averages give equal weight to the five capability dimensions. Bold denotes the best value for each metric among the compared methods.}
\label{tab:robodojo_results}
\footnotesize
\setlength{\tabcolsep}{3pt}
\setlength{\arrayrulewidth}{0.6pt}
\renewcommand{\arraystretch}{1.15}
\begin{tabular*}{\textwidth}{@{\extracolsep{\fill}}*{7}{c}@{}}
\hline
\multirow{2}{*}{\textbf{Method}} & \multicolumn{6}{c}{Score / Success (\%)}\\
& \textbf{Generalization} & \textbf{Precision} & \textbf{Long-Horizon} & \textbf{Memory} & \textbf{Open} & \textbf{Average}\\
\hline
ACT~\cite{act} & 0.69 / 0.56 & 0.85 / 0.00 & 1.73 / 0.92 & 1.65 / 0.13 & 0.00 / 0.00 & 0.98 / 0.32\\
LDA-1B~\cite{lda1b} & 0.71 / 0.17 & 3.21 / 0.50 & 1.92 / 0.08 & 2.08 / 1.78 & 0.00 / 0.00 & 1.58 / 0.51\\
RDT-1B~\cite{rdt1b} & 0.56 / 0.33 & 0.38 / 0.00 & 1.13 / 0.00 & 0.49 / 0.33 & 0.00 / 0.00 & 0.51 / 0.13\\
$\pi_{0.5}$~\cite{pi05} & \textbf{13.38 / 8.17} & 12.40 / 5.50 & 23.54 / 14.67 & 5.89 / 4.67 & 1.98 / 1.67 & 11.44 / 6.93\\
StarVLA-OFT~\cite{starvla} & 7.41 / 4.78 & 16.08 / 10.17 & 14.28 / 6.17 & 1.74 / 1.67 & 1.41 / 1.33 & 8.18 / 4.82\\
VLAct~\cite{vlact} & 9.54 / 6.28 & \textbf{20.57 / 15.17} & 20.12 / 13.67 & 0.66 / 0.56 & \textbf{2.37 / 2.25} & 10.65 / 7.58\\
AHA-WAM~\cite{ahawam} & 5.79 / 3.28 & 5.86 / 2.42 & 8.61 / 2.67 & 2.97 / 2.78 & 0.88 / 0.83 & 4.82 / 2.39\\
Fast-WAM~\cite{fastwam} & 2.34 / 1.11 & 1.96 / 0.00 & 9.14 / 5.17 & 3.55 / 3.44 & 0.42 / 0.42 & 3.48 / 2.03\\
GigaWorld-Policy~\cite{gigaworld} & 5.34 / 2.89 & 6.15 / 1.83 & 15.51 / 8.92 & 3.46 / 2.22 & 0.54 / 0.50 & 6.20 / 3.27\\
\textbf{Ours} & 11.20 / 7.67 & 19.26 / 14.25 & \textbf{24.30 / 16.17} & \textbf{7.01 / 5.78} & 1.61 / 1.58 & \textbf{12.68 / 9.09}\\
\hline
\end{tabular*}
\end{table*}

\noindent\textbf{RoboTwin results.}
The initial kinematics-regularized discovery stage identifies four active skill abstractions in the RoboTwin demonstrations. We accordingly instantiate four MLP action experts, each with 65M parameters, assigning one expert to each discovered abstraction. It achieves 91.04\% success under Clean and 90.38\% under Randomized, averaging 90.7\% and leading the compared methods in both conditions (Table~\ref{tab:robotwin_results}). Its gain over Qwen-OFT supports the feasibility of covering diverse tasks with a small set of simple experts trained on coherently organized demonstrations.

\noindent\textbf{RoboDojo results.}
RoboDojo further examines the capabilities underlying extended execution. Each experimental setting is evaluated with three random seeds, and the reported results are averaged across seeds. We achieve an average score of 12.68 and a success rate of 9.09\%(Table~\ref{tab:robodojo_results}).

The advantages occur in Long-Horizon and Memory, where our method leads in both metrics, attaining scores of 24.30 and 7.01 and success rates of 16.17\% and 5.78\%, respectively. The gains in sequential tasks support our motivation to translate demonstrations into action abstractions shared across tasks. Open success remains limited at 1.58\%, identifying transfer to unseen task specifications as a remaining challenge.

\begin{figure*}[!t]
    \centering
    \includegraphics[width=\textwidth]{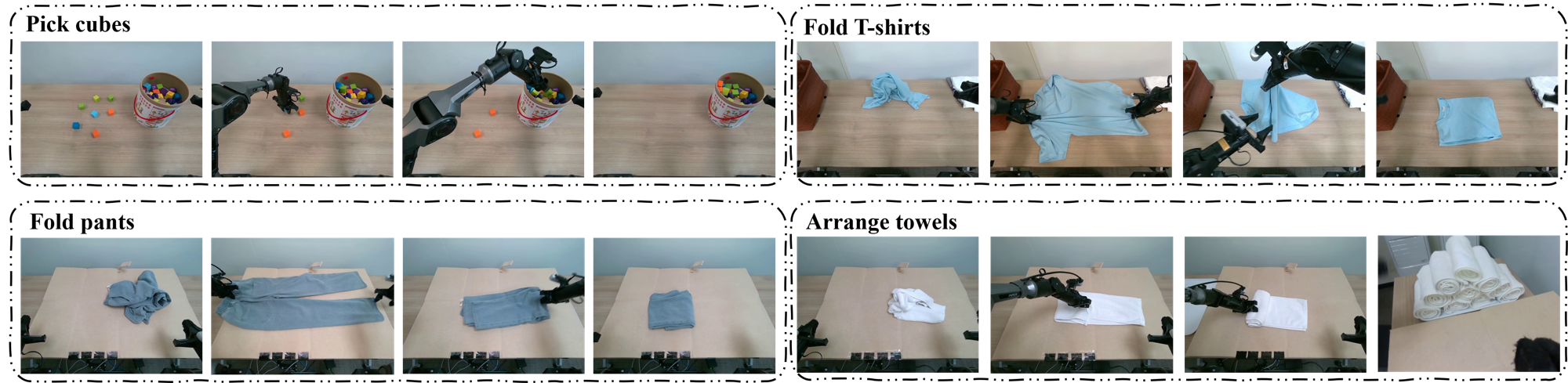}
    \caption{Real-world task execution with our method}
    \label{fig:real_robot_execution}
\end{figure*}

\subsection{Real-World Experiments}
\label{sec:real_robot_experiments}

\noindent\textbf{Tasks and setup.}
We further evaluate on the AgileX CobotMagic platform
using four long-horizon manipulation tasks:
\emph{Pick Cubes}, \emph{Fold T-Shirts},
\emph{Fold Pants}, and \emph{Arrange Towels} (Fig.~\ref{fig:real_robot_execution}).
Depending on task complexity, the mean completion time spans from 30 seconds to 3 minutes. These tasks span complementary execution
demands, from repeated local motions to the composition
of different manipulation stages.

\emph{Pick Cubes} emphasizes consistent execution of
recurring manipulation behaviors. The two garment-folding
tasks require sustained control as the geometry of the
manipulated object changes throughout execution.
\emph{Arrange Towels} places the strongest demand on
composing different motion patterns across successive
stages. Together, these tasks examine whether the learned
abstractions support both coherent local control and
coordination over extended task sequences.

\noindent\textbf{Baselines and training data.}
We compare our method with Diffusion Policy
(DP)~\cite{diffusionpolicy}, $\pi_{0.5}$~\cite{pi05},
StarVLA-OFT~\cite{starvla}, and AtomicVLA~\cite{atomicvla}.
DP provides a diffusion-based action policy, while
$\pi_{0.5}$ represents a pretrained generalist VLA model.
StarVLA provides a structurally related VLM--action-head
baseline, and AtomicVLA evaluates an alternative approach
to organizing execution through atomic skills.
These comparisons cover different approaches to action
generation and behavioral organization.

For each task, all methods are trained on the same set
of 300 demonstrations. Success rate alone does not capture partial progress in long-horizon tasks. We therefore divide each task into five stages and report mean task completion, defined as the average fraction of stages completed across trials.

\begin{figure*}[t]
    \centering
    \includegraphics[width=\textwidth]{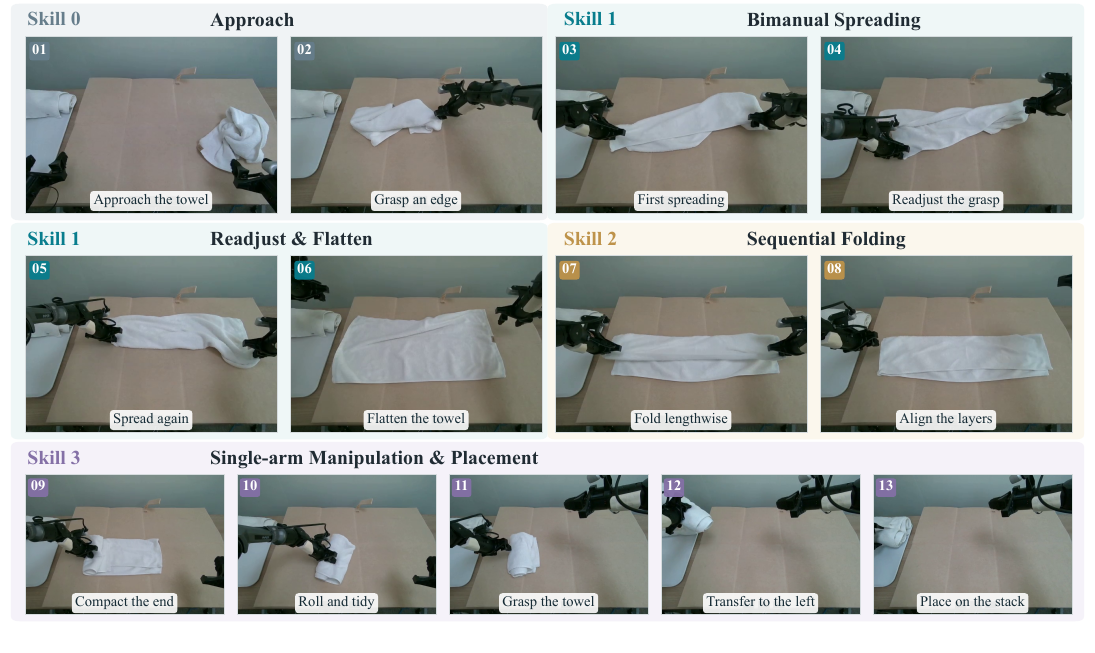}
    \caption{Real-robot towel manipulation workflow. From left to right and top to bottom: approach (Skill 0), repeated bimanual spreading (Skill 1), folding (Skill 2), and single-arm tidying and stacking (Skill 3). }
    \label{fig:towel}
\end{figure*}

While $\pi_{0.5}$ holds a narrow margin on Pick Cubes due to the advantages of large-scale VLA pretraining in open-space visual grounding and single-shot grasping precision, garment and towel manipulation demands multi-stage transitions in contact dynamics under continuous object deformation. Table~\ref{tab:real_robot_success} shows that our method achieves the highest success rates and mean completion on the garment and towel tasks. Towel arrangement (Fig.~\ref{fig:towel}) particularly highlights this advantage: bimanual spreading, folding, and single-arm tidying and stacking involve distinct motion demands, while each stage establishes the towel configuration required by the next. Specialization across action skills addresses these different demands, while coordinated expert deployment sustains execution across heterogeneous stages, supporting both task progress and success.

\begin{table*}[t]
    \centering
    \caption{Real-robot performance over 50 trials per task. Entries report success count / mean task completion.}
    \label{tab:real_robot_success}
    \small
    \setlength{\arrayrulewidth}{0.6pt}
    \renewcommand{\arraystretch}{1.15}

    \begin{tabular*}{\textwidth}
        {@{\extracolsep{\fill}}lcccc@{}}
        \hline
        Method
        & Pick Cubes
        & Fold T-Shirts
        & Fold Pants
        & Arrange Towels \\
        \hline
        DP
        & 23 / 0.57 & 6 / 0.14 & 5 / 0.16  & 0 / 0.04 \\
        $\pi_{0.5}$
        & 42 / 0.91 & 38 / 0.85   & 34 / 0.78 & 16 / 0.44 \\
        StarVLA-OFT
        & 34 / 0.74 & 11 / 0.26 & 8 / 0.21   & 8 / 0.23 \\
        AtomicVLA
        & 39 / 0.84 & 35 / 0.78 & 37 / 0.80  & 28 / 0.63 \\
        \textbf{Ours}
        & 40 / 0.86 & 44 / 0.91 & 41 / 0.87  & 34 / 0.82 \\
        \hline
    \end{tabular*}
\end{table*}

\subsection{Few-Shot Cross-Task Experiments}
\label{sec:few_shot_experiments}

We further investigate whether the behavioral structure learned
from clothes folding can support adaptation to tasks with different
manipulation goals. We compare our framework with $\pi_{0.5}$ on
two long-horizon real-world tasks: package stowing and tabletop tidying.
Both methods are first trained on the same clothes-folding
demonstrations and subsequently adapted using
$N\in\{10,50\}$ demonstrations per target task.

\begin{figure}[t]
    \centering
    \includegraphics[width=\columnwidth]{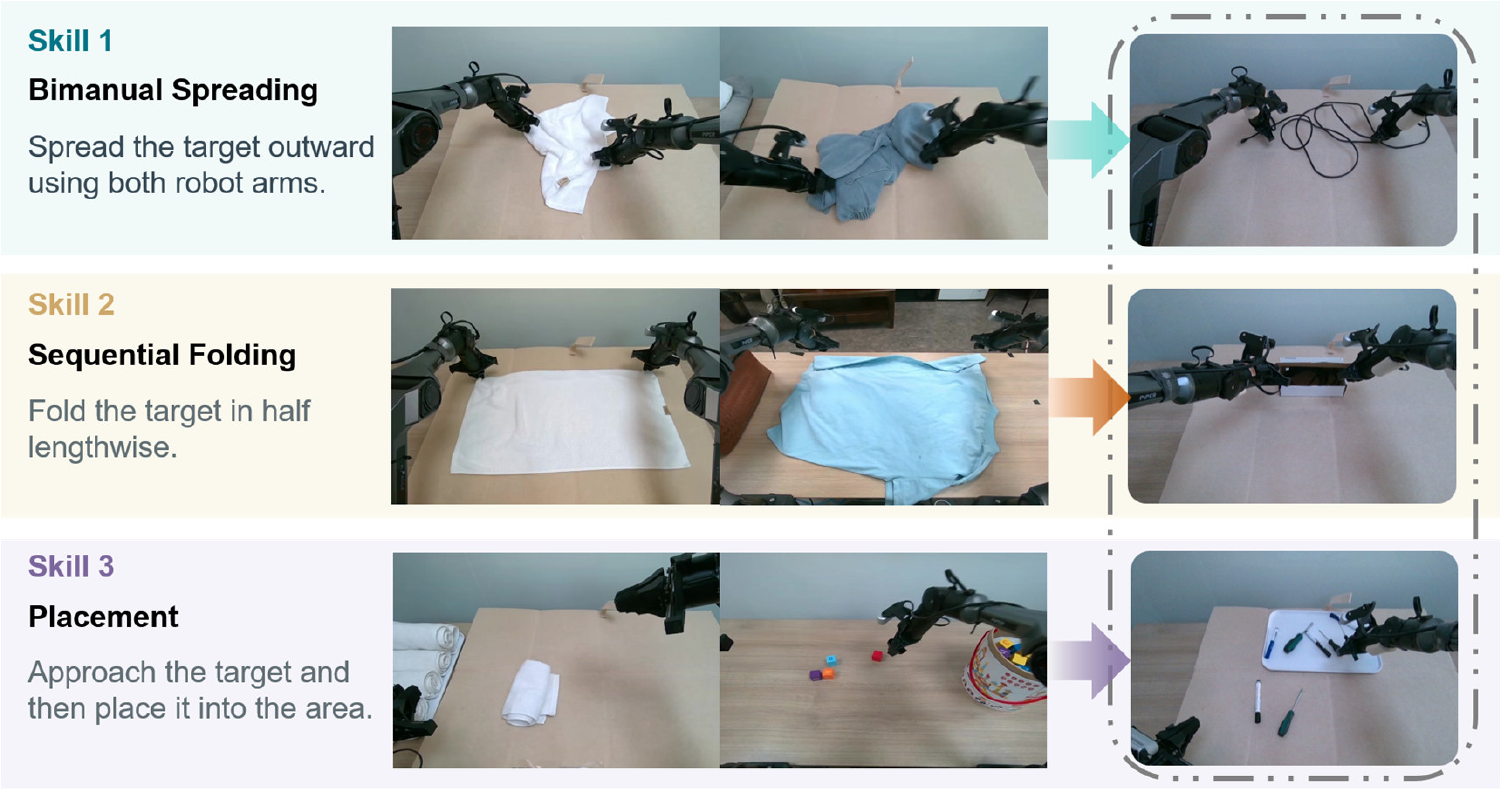}
    \caption{Few-shot transfer across tasks through skill abstraction reuse.
    }
    \label{fig:few_shot_res}
\end{figure}

\begin{figure}[t]
    \centering
    \includegraphics[width=\columnwidth]{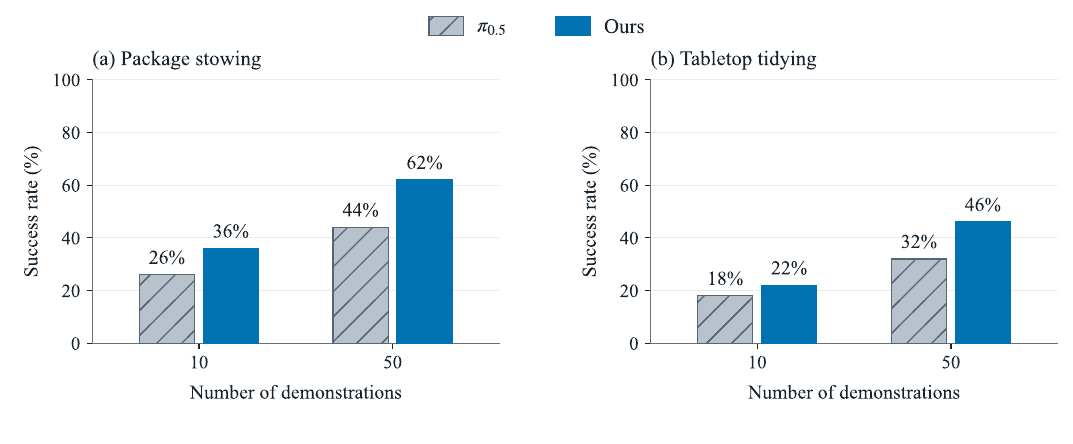}
    \caption{Few-shot cross-task adaptation on (a) package stowing
    and (b) tabletop tidying. Bars show success rates.
    }
    \label{fig:few_shot_reuse}
\end{figure}

As shown in Figs.~\ref{fig:few_shot_res} and~\ref{fig:few_shot_reuse}, our method outperforms $\pi_{0.5}$ on package stowing and tabletop tidying at both demonstration budgets, with the advantage increasing as more demonstrations become available, particularly on tabletop tidying. These gains suggest that specialization around shared action structures and conditional action mappings provides a useful basis for adapting learned behaviors to new tasks.

\begin{table*}[t]
    \centering
    \caption{Discovery ablation on RoboDojo.
    Entries report score / success rate (\%).
    All $\lambda$ settings retain action reconstruction;
    $\lambda=0$ removes the motion-template contribution.
    The final row removes action reconstruction.
    $K$ denotes the retained skill count,
    and Mean averages the five task categories.}
    \label{tab:ablation_discovery_objective}
    \label{tab:ablation_template_weight}
    \footnotesize
    \setlength{\tabcolsep}{3pt}
    \renewcommand{\arraystretch}{1.15}
    \begin{tabular*}{\textwidth}
        {@{\extracolsep{\fill}}lccccccc@{}}
        \hline
        Setting
        & $K$
        & Generalization
        & Precision
        & Long-Horizon
        & Memory
        & Open
        & Mean \\
        \hline
        $\lambda=0$
        & 4
        & 11.59 / 8.11
        & 18.43 / 13.58
        & 19.56 / 12.25
        & 6.82 / 5.56
        & 1.67 / 1.58
        & 11.61 / 8.22 \\
        $\lambda=0.1$
        & 5
        & 11.20 / 7.67
        & 19.26 / 14.25
        & 24.30 / 16.17
        & 7.01 / 5.78
        & 1.61 / 1.58
        & \textbf{12.68 / 9.09} \\
        $\lambda=0.2$
        & 5
        & 10.15 / 6.72
        & 19.14 / 14.50
        & 22.09 / 13.75
        & 7.18 / 5.89
        & 1.85 / 1.75
        & 12.08 / 8.52 \\
        $\lambda=0.5$
        & 6
        & 10.67 / 7.17
        & 20.71 / 15.67
        & 19.41 / 12.33
        & 6.58 / 5.44
        & 1.45 / 1.33
        & 11.77 / 8.39 \\
        $\lambda=1$
        & 6
        & 9.82 / 6.33
        & 20.67 / 16.33
        & 22.26 / 14.50
        & 4.97 / 3.78
        & 1.82 / 1.75
        & 11.91 / 8.54 \\
        \hline
        \shortstack[l]{W/o action reconstruction}
        & 6 & 10.69 / 7.17 & 19.30 / 14.08 & 20.00 / 13.67 & 6.24 / 5.00 & 1.38 / 1.25 & 11.52 / 8.23 \\
        \hline
    \end{tabular*}
\end{table*}

\begin{table}[t]
    \centering
    \caption{Expert organization on RoboTwin.
    Parameter counts refer to action models.
    Ours retains the initial mode assignments
    throughout policy learning.}
    \label{tab:ablation_data_organization}
    \footnotesize
    \setlength{\tabcolsep}{3pt}
    \renewcommand{\arraystretch}{1.12}
    \begin{tabular*}{\columnwidth}
        {@{\extracolsep{\fill}}lcccc@{}}
        \hline
        Variant
        & Experts
        & \shortstack{Total\\(M)}
        & \shortstack{Active\\(M)}
        & \shortstack{Success\\(\%)} \\
        \hline
        Single head
        & 1 & 260 & 260 & 87.4 \\
        Implicit routing
        & 4 & 260 & 65 & 86.6 \\
        Random partition
        & 4 & 260 & 65 & 86.4 \\
        Motion clustering
        & 4 & 260 & 65 & 88.2 \\
        Ours
        & 4 & 260 & 65 & 89.3 \\
        \hline
    \end{tabular*}
\end{table}

\begin{table}[t]
\centering
\caption{Progressive ablation of causal routing memory and posterior refinement on RoboDojo Long-Horizon tasks.}
\label{tab:posterior_refinement}
\footnotesize
\setlength{\arrayrulewidth}{0.6pt}
\begin{tabular*}{\columnwidth}{@{\extracolsep{\fill}}lrr@{}}
\hline
Variant & Score & Success (\%) \\
\hline
MLP router (fixed assignments) & 19.68 & 13.28 \\
GRU router (fixed assignments) & 22.07 & 14.25 \\
\textbf{GRU router + refinement (Ours)} & \textbf{24.30} & \textbf{16.17} \\
\hline
\end{tabular*}
\end{table}

\begin{table}[t]
    \centering
    \caption{Sensitivity to candidate mode capacity
    on RoboDojo. Active counts are averaged over
    three discovery runs.}
    \label{tab:ablation_modality_capacity}
    \footnotesize
    \setlength{\tabcolsep}{3pt}
    \renewcommand{\arraystretch}{1.12}
    \begin{tabular*}{\columnwidth}
        {@{\extracolsep{\fill}}lccccc@{}}
        \hline
        Candidate limit $K_{\max}$
        & 4 & 6 & 8 & 10 & 12 \\
        \hline
        Mean active count $K$
        & 4 & 5 & 5 & 5 & 5 \\
        \hline
    \end{tabular*}
\end{table}

\subsection{Ablation Studies}
\label{sec:ablation}

In this section, we examine how demonstration organization affects expert learning, how the discovery objective determines the initial partition, and how causal routing memory and posterior refinement affect long-horizon execution. We also assess the sensitivity of skill discovery to candidate capacity and the strength of kinematic regularization.

\noindent\textbf{Action reconstruction and motion templates.}
We investigate their contributions on RoboDojo by varying the
template weight $\lambda$ and separately removing action
reconstruction. The temporal continuity prior and candidate
expert capacity remain unchanged.

As shown in Table~\ref{tab:ablation_discovery_objective},
a moderate template weight ($\lambda=0.1$) achieves the best
mean performance, while omitting either component yields
lower performance. This pattern is consistent with their
complementary roles. Action reconstruction guides the grouping
of motion segments through observation--action relationships
that a shared conditional predictor can explain. Motion templates
further encourage the groups to capture ordered motion processes
recurring across demonstrations. Together, these criteria connect
consistency in motion structure with the conditional action
mappings that the experts subsequently learn.

Stronger kinematic template constraints place greater emphasis on trajectory consistency, potentially encouraging finer motion specialization.
This interpretation is consistent with the gains on Precision,
although the benefits do not extend uniformly across categories.
Removing action reconstruction also lowers mean performance,
suggesting that motion regularity alone may not adequately capture
the observation-action relationships needed by the experts.
Together, these patterns support balancing the two criteria.

\noindent\textbf{Demonstration organization and expert learning.}
On RoboTwin, we compare allocation strategies using the same total action-model capacity, demonstrations, and policy-learning updates. Table~\ref{tab:ablation_data_organization} shows that multiple experts alone do not ensure effective specialization. Random partitioning provides no shared behavioral structure, while motion clustering introduces kinematic coherence without explicitly assessing whether the grouped behaviors admit a common conditional action model. Our method considers both ordered motion structure and action reconstruction, encouraging each expert to learn recurring motion processes together with the observation--action relationships needed to realize them. This organization provides coherent learning problems while retaining variation across observations and tasks, helping explain its advantage over the alternative allocations. Since assignments remain fixed throughout policy learning, the comparison highlights the value of the discovered partition as a foundation for expert specialization and execution.

\noindent\textbf{Causal routing memory and posterior refinement.}
To isolate the contributions of history-dependent routing and iterative allocation updates, we conduct a progressive ablation on RoboDojo Long-Horizon tasks (Table~\ref{tab:posterior_refinement}). Under fixed initial assignments, replacing the router's recurrent GRU with a memoryless feedforward MLP conditioned solely on instantaneous observations markedly degrades both task progress and completion. In multi-stage tasks, distinct execution phases frequently pass through visually similar workspace configurations; without recurrent state tracking, a memoryless router suffers from state aliasing across stages and triggers premature or oscillatory expert switches. Incorporating GRU memory resolves this temporal ambiguity, while subsequently enabling posterior refinement yields a further consistent improvement. Because initial segments are discovered before the experts specialize, boundary frames assigned under a static prior often misalign with the control regimes each expert ultimately masters. Re-evaluating responsibilities using specialized expert likelihoods alongside the causal routing prior shifts training allocations toward segments that are both physically reconstructible and predictable from observation history, tightening the alignment between offline training partitions and online closed-loop execution.

\noindent\textbf{Candidate skill capacity.}
Finally, we examine whether increasing the available
capacity substantially expands the discovered repertoire.
We vary the candidate limit $K_{\max}$ on RoboDojo.
Across three discovery runs per setting, increasing $K_{\max}$
from 4 to 12 changes the mean active count only from
4 to 5
(Table~\ref{tab:ablation_modality_capacity}).
The effective repertoire thus remains compact over
the tested range, demonstrating that available capacity
and retained mode count need not grow together.

\subsection{Expert Specialization Analysis}
\label{sec:mode_specialization}

\begin{figure}[t]
    \centering
    \includegraphics[width=\columnwidth]{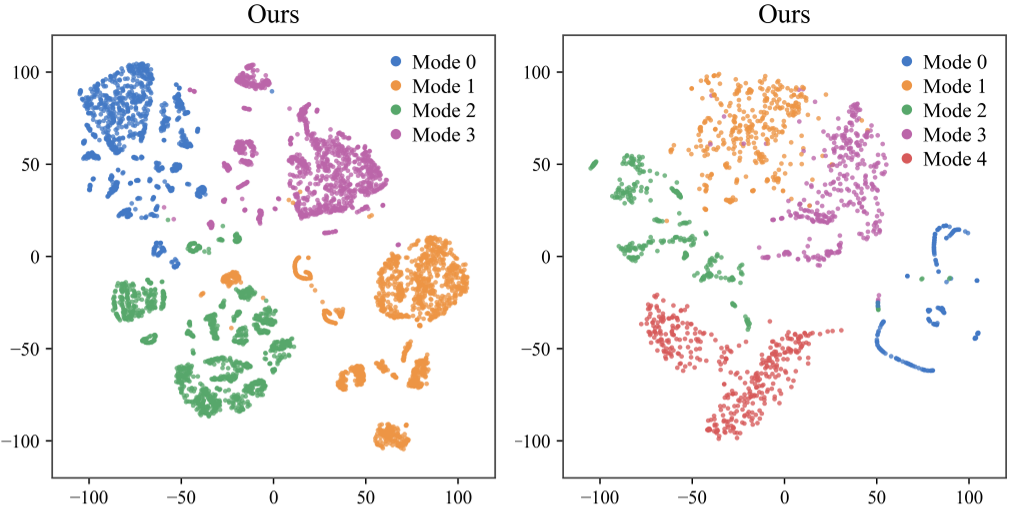}
    \caption{t-SNE visualization of discovered action modes.
    Left: RoboTwin simulation data.
    Right: RoboDojo simulation data.
    }
    \label{fig:mode_tsne}
\end{figure}

We examine how reconstruction-driven skill abstraction discovery organizes
demonstrations and supports expert specialization.
Figure~\ref{fig:mode_tsne} visualizes the learned representations
on RoboTwin and RoboDojo using t-SNE~\cite{tsne}. Different skills occupy
largely distinct regions, while subclusters within individual
modes reveal variation within the learned partition.

\begin{figure}[!t]
    \centering
    \includegraphics[width=\columnwidth]{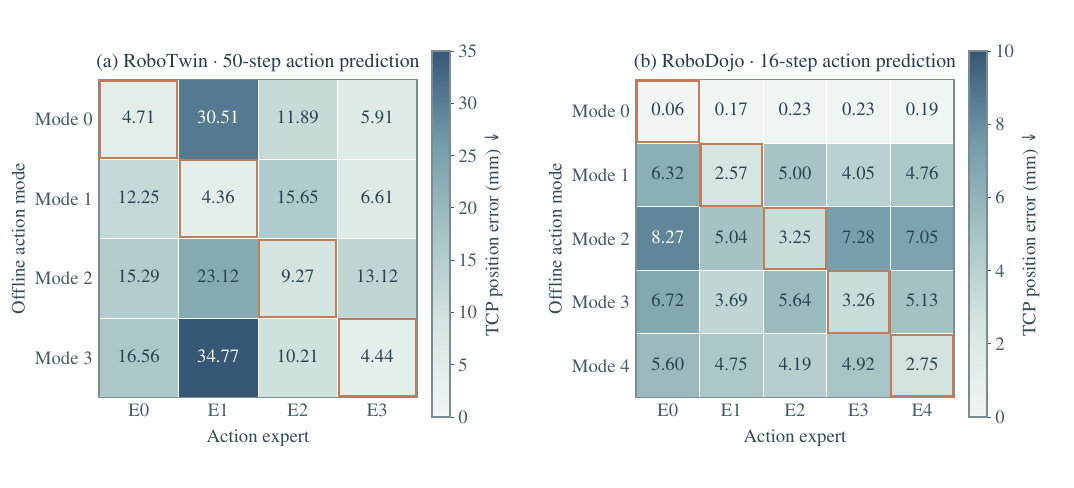}
    \caption{Cross-expert action prediction TCP errors on RoboTwin (left) and RoboDojo (right). Rows denote discovered modes,
and columns denote action experts.}
    \label{fig:cross_expert_error}
\end{figure}

To connect this representational structure with control
capabilities, we evaluate all experts on the same observations
and group their action prediction errors by skill.
As shown in Fig.~\ref{fig:cross_expert_error}, each mode is best
predicted by its corresponding expert on both benchmarks.
This consistent pattern indicates that the discovered partition
identifies subsets of demonstrations that favor different
specialized policies. Together, these results connect
unsupervised mode discovery with complementary expert
capabilities. Their deployment in long-horizon manipulation
further requires coordinating which expert acts as execution
progresses across skills, motivating our memory-conditioned
router for context-dependent selection and coherent handoffs.

\section{Conclusion}
\label{sec:conclusion}
We presented  a framework for discovering action abstractions from unsegmented demonstrations and coordinating specialized experts during execution. By linking shared motion structure with conditional action predictability, it organizes demonstrations into coherent learning units without predefined skill categories or annotated subtask boundaries. Simulation and real-robot results show that a compact set of these units supports expert specialization, sustained execution across heterogeneous manipulation stages, and few-shot adaptation to new tasks. Generalization to unseen task specifications remains limited, and the learned skills still require an interface for agent-level use. Future work will focus on developing agent-callable action skills with explicit goals, allowing agents to compose learned behaviors and adapt their plans through execution feedback.



\begin{thebibliography}{10}
\providecommand{\url}[1]{#1}
\csname url@samestyle\endcsname
\providecommand{\newblock}{\relax}
\providecommand{\bibinfo}[2]{#2}
\providecommand{\BIBentrySTDinterwordspacing}{\spaceskip=0pt\relax}
\providecommand{\BIBentryALTinterwordstretchfactor}{4}
\providecommand{\BIBentryALTinterwordspacing}{\spaceskip=\fontdimen2\font plus
\BIBentryALTinterwordstretchfactor\fontdimen3\font minus
  \fontdimen4\font\relax}
\providecommand{\BIBforeignlanguage}[2]{{%
\expandafter\ifx\csname l@#1\endcsname\relax
\typeout{** WARNING: IEEEtran.bst: No hyphenation pattern has been}%
\typeout{** loaded for the language `#1'. Using the pattern for}%
\typeout{** the default language instead.}%
\else
\language=\csname l@#1\endcsname
\fi
#2}}
\providecommand{\BIBdecl}{\relax}
\BIBdecl

\bibitem{pi0}
\BIBentryALTinterwordspacing
K.~Black \emph{et~al.}, ``{$\pi_0$: A Vision-Language-Action Flow Model for
  General Robot Control},'' in \emph{Proceedings of Robotics: Science and
  Systems}, LosAngeles, CA, USA, June 2025. [Online]. Available:
  \url{https://doi.org/10.15607/RSS.2025.XXI.010}
\BIBentrySTDinterwordspacing

\bibitem{zhang2026omniverifierm1}
\BIBentryALTinterwordspacing
X.~Zhang \emph{et~al.}, ``{OmniVerifier-M1: Multimodal Meta-Verifier with
  Explicit Structured Recalibration},'' arXiv:2605.28805, 2026. [Online].
  Available: \url{https://arxiv.org/abs/2605.28805}
\BIBentrySTDinterwordspacing

\bibitem{vjepa2}
\BIBentryALTinterwordspacing
M.~Assran \emph{et~al.}, ``{V-JEPA 2: Self-Supervised Video Models Enable
  Understanding, Prediction and Planning},'' arXiv:2506.09985, 2025. [Online].
  Available: \url{https://doi.org/10.48550/arXiv.2506.09985}
\BIBentrySTDinterwordspacing

\bibitem{saycan}
\BIBentryALTinterwordspacing
B.~Ichter \emph{et~al.}, ``{Do As I Can, Not As I Say: Grounding Language in
  Robotic Affordances},'' in \emph{Proceedings of the 6th Conference on Robot
  Learning}, ser. Proceedings of Machine Learning Research, vol. 205.\hskip 1em
  plus 0.5em minus 0.4em\relax PMLR, 2023, pp. 287--318. [Online]. Available:
  \url{https://proceedings.mlr.press/v205/ichter23a.html}
\BIBentrySTDinterwordspacing

\bibitem{taco}
\BIBentryALTinterwordspacing
K.~Shiarlis, M.~Wulfmeier, S.~Salter, S.~Whiteson, and I.~Posner, ``{TACO}:
  Learning task decomposition via temporal alignment for control,'' in
  \emph{Proceedings of the 35th International Conference on Machine Learning},
  ser. Proceedings of Machine Learning Research, vol.~80.\hskip 1em plus 0.5em
  minus 0.4em\relax PMLR, 2018, pp. 4654--4663. [Online]. Available:
  \url{https://proceedings.mlr.press/v80/shiarlis18a.html}
\BIBentrySTDinterwordspacing

\bibitem{skillnet}
\BIBentryALTinterwordspacing
S.~Xie \emph{et~al.}, ``{SkillNet}: Hierarchical skill modeling for
  compositional generalization in vision-language action models,'' in
  \emph{Proceedings of the 43rd International Conference on Machine Learning},
  ser. Proceedings of Machine Learning Research, vol. 306.\hskip 1em plus 0.5em
  minus 0.4em\relax PMLR, 2026, pp. 139\,817--139\,846. [Online]. Available:
  \url{https://proceedings.mlr.press/v306/xie26ac.html}
\BIBentrySTDinterwordspacing

\bibitem{ma_bc}
\BIBentryALTinterwordspacing
Z.~Sheebaelhamd, L.~Viano, V.~Cevher, and C.~Vernade, ``{Split the Differences,
  Pool the Rest: Provably Efficient Multi-Objective Imitation},''
  arXiv:2605.12000, 2026. [Online]. Available:
  \url{https://doi.org/10.48550/arXiv.2605.12000}
\BIBentrySTDinterwordspacing

\bibitem{geometric_entropy}
\BIBentryALTinterwordspacing
Q.~Luo, R.~Liu, P.~Zhou, X.~Zhou, and Y.~Yang, ``{Geometric Entropy: When
  Trajectory Diversity Helps and Hurts in Imitation Learning},''
  arXiv:2606.20871, 2026. [Online]. Available:
  \url{https://doi.org/10.48550/arXiv.2606.20871}
\BIBentrySTDinterwordspacing

\bibitem{kinrt}
\BIBentryALTinterwordspacing
T.~Yang, Y.~Zheng, J.~Wang, W.-B. Kou, R.~Li, and Y.~Yang, ``{Route by
  Kinematics, Act by Observation: Kinematics-Supervised Expert Routing in
  {MoE}-Augmented {VLA}},'' arXiv:2607.26807, 2026. [Online]. Available:
  \url{https://arxiv.org/abs/2607.26807}
\BIBentrySTDinterwordspacing

\bibitem{liu2026vidforensicsm1}
\BIBentryALTinterwordspacing
B.~Liu \emph{et~al.}, ``{VidForensics-M1: Meta-Detection Reinforcement Learning
  with Verifiable Temporal Grounding for AI-Generated Video Forensics},''
  arXiv:2608.11201, 2026. [Online]. Available:
  \url{https://arxiv.org/abs/2608.11201}
\BIBentrySTDinterwordspacing

\bibitem{relay_policy}
\BIBentryALTinterwordspacing
A.~Gupta, V.~Kumar, C.~Lynch, S.~Levine, and K.~Hausman, ``{Relay Policy
  Learning: Solving Long-Horizon Tasks via Imitation and Reinforcement
  Learning},'' in \emph{Proceedings of the Conference on Robot Learning}, ser.
  Proceedings of Machine Learning Research, vol. 100.\hskip 1em plus 0.5em
  minus 0.4em\relax PMLR, 2020, pp. 1025--1037. [Online]. Available:
  \url{https://proceedings.mlr.press/v100/gupta20a.html}
\BIBentrySTDinterwordspacing

\bibitem{play_lmp}
\BIBentryALTinterwordspacing
C.~Lynch \emph{et~al.}, ``{Learning Latent Plans from Play},'' in
  \emph{Proceedings of the Conference on Robot Learning}, ser. Proceedings of
  Machine Learning Research, vol. 100.\hskip 1em plus 0.5em minus 0.4em\relax
  PMLR, 2020, pp. 1113--1132. [Online]. Available:
  \url{https://proceedings.mlr.press/v100/lynch20a.html}
\BIBentrySTDinterwordspacing

\bibitem{spirl}
\BIBentryALTinterwordspacing
K.~Pertsch, Y.~Lee, and J.~Lim, ``{Accelerating Reinforcement Learning with
  Learned Skill Priors},'' in \emph{Proceedings of the 2020 Conference on Robot
  Learning}, ser. Proceedings of Machine Learning Research, vol. 155.\hskip 1em
  plus 0.5em minus 0.4em\relax PMLR, 2021, pp. 188--204. [Online]. Available:
  \url{https://proceedings.mlr.press/v155/pertsch21a.html}
\BIBentrySTDinterwordspacing

\bibitem{rth}
\BIBentryALTinterwordspacing
S.~Belkhale \emph{et~al.}, ``{RT-H}: Action hierarchies using language,'' in
  \emph{Proceedings of Robotics: Science and Systems}, Delft, Netherlands, Jul
  2024. [Online]. Available:
  \url{https://www.roboticsproceedings.org/rss20/p049.html}
\BIBentrySTDinterwordspacing

\bibitem{shi2026atomic}
S.~Shi \emph{et~al.}, ``Atomic-wam: Execution-grounded atomic-motion reasoning
  for world action models,'' \emph{arXiv preprint arXiv:2610.20157}, 2026.

\bibitem{inner_monologue}
\BIBentryALTinterwordspacing
W.~Huang \emph{et~al.}, ``{Inner Monologue: Embodied Reasoning through Planning
  with Language Models},'' in \emph{Proceedings of the 6th Conference on Robot
  Learning}, ser. Proceedings of Machine Learning Research, vol. 205.\hskip 1em
  plus 0.5em minus 0.4em\relax PMLR, 2023, pp. 1769--1782. [Online]. Available:
  \url{https://proceedings.mlr.press/v205/huang23c.html}
\BIBentrySTDinterwordspacing

\bibitem{sayplan}
\BIBentryALTinterwordspacing
K.~Rana, J.~Haviland, S.~Garg, J.~Abou-Chakra, I.~Reid, and N.~Suenderhauf,
  ``{SayPlan}: Grounding large language models using {3D} scene graphs for
  scalable robot task planning,'' in \emph{Proceedings of the 7th Conference on
  Robot Learning}, ser. Proceedings of Machine Learning Research, vol.
  229.\hskip 1em plus 0.5em minus 0.4em\relax PMLR, 2023, pp. 23--72. [Online].
  Available: \url{https://proceedings.mlr.press/v229/rana23a.html}
\BIBentrySTDinterwordspacing

\bibitem{atom_bench}
\BIBentryALTinterwordspacing
Z.~Wu \emph{et~al.}, ``{ATOM-Bench}: A real-world benchmark for atomic skills
  and compositional generalization in manipulation policies,''
  arXiv:2606.16826, 2026. [Online]. Available:
  \url{https://arxiv.org/abs/2606.16826}
\BIBentrySTDinterwordspacing

\bibitem{mole_vla}
\BIBentryALTinterwordspacing
R.~Zhang \emph{et~al.}, ``{MoLe-VLA}: Dynamic layer-skipping vision language
  action model via mixture-of-layers for efficient robot manipulation,'' in
  \emph{Proceedings of the AAAI Conference on Artificial Intelligence},
  vol.~40, no.~22, 2026, pp. 18\,764--18\,772. [Online]. Available:
  \url{https://ojs.aaai.org/index.php/AAAI/article/view/38945}
\BIBentrySTDinterwordspacing

\bibitem{fedvla}
\BIBentryALTinterwordspacing
C.~Miao \emph{et~al.}, ``{FedVLA}: Federated vision-language-action learning
  with dual gating mixture-of-experts for robotic manipulation,'' in
  \emph{Proceedings of the IEEE/CVF International Conference on Computer
  Vision}, 2025, pp. 6904--6913. [Online]. Available:
  \url{https://ieeexplore.ieee.org/document/11445546}
\BIBentrySTDinterwordspacing

\bibitem{moe_3d}
\BIBentryALTinterwordspacing
Y.~Ma, Z.~Xu, and I.~King, ``{3D-MoE}: Towards spatial intelligence with
  mixture-of-experts for {3D} reasoning and action generation,'' in
  \emph{Proceedings of the 2026 Conference on Empirical Methods in Natural
  Language Processing}.\hskip 1em plus 0.5em minus 0.4em\relax Budapest,
  Hungary: Association for Computational Linguistics, 2026, pp.
  29\,624--29\,643. [Online]. Available:
  \url{https://aclanthology.org/2026.emnlp-main.1301/}
\BIBentrySTDinterwordspacing

\bibitem{adamoe}
\BIBentryALTinterwordspacing
W.~Shen \emph{et~al.}, ``{Expertise need not monopolize: Action-Specialized
  Mixture of Experts for Vision-Language-Action Learning},'' arXiv:2510.14300,
  2025. [Online]. Available: \url{https://arxiv.org/abs/2510.14300}
\BIBentrySTDinterwordspacing

\bibitem{smolvla_moe}
\BIBentryALTinterwordspacing
S.~Zhang \emph{et~al.}, ``{SmolVLA-MoE}: Sparse mixture-of-experts for
  efficient multi-task robotic manipulation,'' arXiv:2610.30732, 2026.
  [Online]. Available: \url{https://arxiv.org/abs/2610.30732}
\BIBentrySTDinterwordspacing

\bibitem{mode}
\BIBentryALTinterwordspacing
M.~Reuss, J.~Pari, P.~Agrawal, and R.~Lioutikov, ``{Efficient Diffusion
  Transformer Policies with Mixture of Expert Denoisers for Multitask
  Learning},'' in \emph{Proceedings of the International Conference on Learning
  Representations}, 2025. [Online]. Available:
  \url{https://proceedings.iclr.cc/paper_files/paper/2025/hash/2bfc4acb2e5c4af1576d14b0df9a664c-Abstract-Conference.html}
\BIBentrySTDinterwordspacing

\bibitem{vdd}
\BIBentryALTinterwordspacing
H.~Zhou \emph{et~al.}, ``{Variational Distillation of Diffusion Policies into
  Mixture of Experts},'' in \emph{Advances in Neural Information Processing
  Systems}, vol.~37, 2024, pp. 12\,739--12\,766. [Online]. Available:
  \url{https://proceedings.neurips.cc/paper_files/paper/2024/hash/175fa4fc8f275f877ec85340131c5d7a-Abstract-Conference.html}
\BIBentrySTDinterwordspacing

\bibitem{moedp}
\BIBentryALTinterwordspacing
B.~Cheng \emph{et~al.}, ``{MoE-DP}: An {MoE}-enhanced diffusion policy for
  robust long-horizon robotic manipulation with skill decomposition and failure
  recovery,'' arXiv:2511.05007, 2025. [Online]. Available:
  \url{https://arxiv.org/abs/2511.05007}
\BIBentrySTDinterwordspacing

\bibitem{emergent_moe}
\BIBentryALTinterwordspacing
S.~Shah, R.~Jhaveri, T.~K.~T. Kalidoss, C.~Nimonkar, I.~Javali, and D.~Shah,
  ``{Emergent Compositional Skills in Mixture-of-Experts {VLAs}},''
  arXiv:2607.20771, 2026, accepted to the 2nd Workshop on Compositional
  Learning at ICML 2026. [Online]. Available:
  \url{https://arxiv.org/abs/2607.20771}
\BIBentrySTDinterwordspacing

\bibitem{pamae}
\BIBentryALTinterwordspacing
J.~Yang, T.~Yang, X.~Chang, F.~Chao, C.~Shang, and Q.~Shen, ``{PAMAE}:
  Phase-aware-{MoE} action experts towards reliable flow-matching
  vision-language-action policies,'' arXiv:2606.27144, 2026. [Online].
  Available: \url{https://arxiv.org/abs/2606.27144}
\BIBentrySTDinterwordspacing

\bibitem{dialogvla}
\BIBentryALTinterwordspacing
J.~Choi, H.~Kim, I.~Jin, and D.~Kim, ``{DialogVLA}: Bridging reasoning action
  in bimanual manipulation via parallel mixture-of-experts,'' in
  \emph{Proceedings of the IEEE/RSJ International Conference on Intelligent
  Robots and Systems}, 2026. [Online]. Available:
  \url{https://jjjenghi.github.io/dialogvla/static/paper/DialogVLA.pdf}
\BIBentrySTDinterwordspacing

\bibitem{smp}
\BIBentryALTinterwordspacing
C.~Hao, X.~Zhai, Y.~Liu, and H.~Soh, ``{Abstracting Robot Manipulation Skills
  via Mixture-of-Experts Diffusion Policies},'' in \emph{Proceedings of the
  International Conference on Learning Representations}, 2026. [Online].
  Available:
  \url{https://proceedings.iclr.cc/paper_files/paper/2026/hash/5fc5cad933c5ad19427268828cfd7d11-Abstract-Conference.html}
\BIBentrySTDinterwordspacing

\bibitem{moira}
\BIBentryALTinterwordspacing
D.~Kuzmenko and N.~Shvai, ``{MoIRA}: Modular instruction routing architecture
  for multi-task robotics,'' \emph{Neurocomputing}, vol. 674, p. 132962, 2026.
  [Online]. Available:
  \url{https://www.sciencedirect.com/science/article/pii/S0925231226003590}
\BIBentrySTDinterwordspacing

\bibitem{niekum_grounded}
\BIBentryALTinterwordspacing
S.~Niekum, S.~Osentoski, G.~Konidaris, S.~Chitta, B.~Marthi, and A.~G. Barto,
  ``{Learning grounded finite-state representations from unstructured
  demonstrations},'' \emph{The International Journal of Robotics Research},
  vol.~34, no.~2, pp. 131--157, 2015. [Online]. Available:
  \url{https://journals.sagepub.com/doi/10.1177/0278364914554471}
\BIBentrySTDinterwordspacing

\bibitem{tsc}
\BIBentryALTinterwordspacing
S.~Krishnan \emph{et~al.}, ``{Transition state clustering: Unsupervised
  surgical trajectory segmentation for robot learning},'' \emph{The
  International Journal of Robotics Research}, vol.~36, no. 13--14, pp.
  1595--1618, 2017. [Online]. Available:
  \url{https://journals.sagepub.com/doi/10.1177/0278364917743319}
\BIBentrySTDinterwordspacing

\bibitem{ddo}
\BIBentryALTinterwordspacing
R.~Fox, S.~Krishnan, I.~Stoica, and K.~Goldberg, ``{Multi-Level Discovery of
  Deep Options},'' arXiv:1703.08294, 2017. [Online]. Available:
  \url{https://arxiv.org/abs/1703.08294}
\BIBentrySTDinterwordspacing

\bibitem{ddco}
\BIBentryALTinterwordspacing
S.~Krishnan, R.~Fox, I.~Stoica, and K.~Goldberg, ``{DDCO}: Discovery of deep
  continuous options for robot learning from demonstrations,'' in
  \emph{Proceedings of the 1st Annual Conference on Robot Learning}, ser.
  Proceedings of Machine Learning Research, vol.~78.\hskip 1em plus 0.5em minus
  0.4em\relax PMLR, 2017, pp. 418--437. [Online]. Available:
  \url{https://proceedings.mlr.press/v78/krishnan17a.html}
\BIBentrySTDinterwordspacing

\bibitem{buds}
\BIBentryALTinterwordspacing
Y.~Zhu, P.~Stone, and Y.~Zhu, ``{Bottom-Up Skill Discovery from Unsegmented
  Demonstrations for Long-Horizon Robot Manipulation},'' \emph{IEEE Robotics
  and Automation Letters}, vol.~7, no.~2, pp. 4126--4133, 2022. [Online].
  Available: \url{https://doi.org/10.1109/LRA.2022.3146589}
\BIBentrySTDinterwordspacing

\bibitem{lotus}
\BIBentryALTinterwordspacing
W.~Wan, Y.~Zhu, R.~Shah, and Y.~Zhu, ``{LOTUS}: Continual imitation learning
  for robot manipulation through unsupervised skill discovery,'' in
  \emph{Proceedings of the IEEE International Conference on Robotics and
  Automation}, 2024, pp. 537--544. [Online]. Available:
  \url{https://doi.org/10.1109/ICRA57147.2024.10611129}
\BIBentrySTDinterwordspacing

\bibitem{uvd}
\BIBentryALTinterwordspacing
Z.~Zhang \emph{et~al.}, ``{Universal Visual Decomposer: Long-Horizon
  Manipulation Made Easy},'' in \emph{Proceedings of the IEEE International
  Conference on Robotics and Automation}, 2024, pp. 6973--6980. [Online].
  Available: \url{https://doi.org/10.1109/ICRA57147.2024.10611125}
\BIBentrySTDinterwordspacing

\bibitem{compile}
\BIBentryALTinterwordspacing
T.~Kipf \emph{et~al.}, ``{CompILE}: Compositional imitation learning and
  execution,'' in \emph{Proceedings of the 36th International Conference on
  Machine Learning}, ser. Proceedings of Machine Learning Research,
  vol.~97.\hskip 1em plus 0.5em minus 0.4em\relax PMLR, 2019, pp. 3418--3428.
  [Online]. Available: \url{https://proceedings.mlr.press/v97/kipf19a.html}
\BIBentrySTDinterwordspacing

\bibitem{skid_raw}
\BIBentryALTinterwordspacing
D.~Tanneberg, K.~Ploeger, E.~Rueckert, and J.~Peters, ``{SKID RAW}: Skill
  discovery from raw trajectories,'' \emph{IEEE Robotics and Automation
  Letters}, vol.~6, no.~3, pp. 4696--4703, 2021. [Online]. Available:
  \url{https://doi.org/10.1109/LRA.2021.3068891}
\BIBentrySTDinterwordspacing

\bibitem{love}
\BIBentryALTinterwordspacing
Y.~Jiang, E.~Z. Liu, B.~Eysenbach, J.~Z. Kolter, and C.~Finn, ``{Learning
  Options via Compression},'' in \emph{Advances in Neural Information
  Processing Systems}, vol.~35, 2022. [Online]. Available:
  \url{https://papers.neurips.cc/paper_files/paper/2022/hash/8567a53e58a9fa4823af356c76ed943c-Abstract-Conference.html}
\BIBentrySTDinterwordspacing

\bibitem{prise}
\BIBentryALTinterwordspacing
R.~Zheng, C.-A. Cheng, H.~Daum\'{e}, III, F.~Huang, and A.~Kolobov, ``{PRISE}:
  {LLM}-style sequence compression for learning temporal action abstractions in
  control,'' in \emph{Proceedings of the 41st International Conference on
  Machine Learning}, ser. Proceedings of Machine Learning Research, vol.
  235.\hskip 1em plus 0.5em minus 0.4em\relax PMLR, 2024, pp. 61\,267--61\,286.
  [Online]. Available: \url{https://proceedings.mlr.press/v235/zheng24b.html}
\BIBentrySTDinterwordspacing

\bibitem{hisd}
\BIBentryALTinterwordspacing
D.~Harvey, G.~Nangue~Tasse, B.~Rosman, B.~Ingram, and S.~James, ``{Unsupervised
  Hierarchical Skill Discovery},'' in \emph{Proceedings of the 43rd
  International Conference on Machine Learning}, ser. Proceedings of Machine
  Learning Research, vol. 306.\hskip 1em plus 0.5em minus 0.4em\relax PMLR,
  2026, pp. 40\,711--40\,737. [Online]. Available:
  \url{https://proceedings.mlr.press/v306/harvey26a.html}
\BIBentrySTDinterwordspacing

\bibitem{variational_inference}
\BIBentryALTinterwordspacing
D.~M. Blei, A.~Kucukelbir, and J.~D. McAuliffe, ``{Variational Inference: A
  Review for Statisticians},'' \emph{Journal of the American Statistical
  Association}, vol. 112, no. 518, pp. 859--877, 2017. [Online]. Available:
  \url{https://doi.org/10.1080/01621459.2017.1285773}
\BIBentrySTDinterwordspacing

\bibitem{attention}
\BIBentryALTinterwordspacing
A.~Vaswani \emph{et~al.}, ``{Attention Is All You Need},'' in \emph{Advances in
  Neural Information Processing Systems}, vol.~30, 2017. [Online]. Available:
  \url{https://proceedings.neurips.cc/paper_files/paper/2017/hash/3f5ee243547dee91fbd053c1c4a845aa-Abstract.html}
\BIBentrySTDinterwordspacing

\bibitem{gru}
\BIBentryALTinterwordspacing
K.~Cho \emph{et~al.}, ``{Learning Phrase Representations using {RNN}
  Encoder{--}Decoder for Statistical Machine Translation},'' in
  \emph{Proceedings of the 2014 Conference on Empirical Methods in Natural
  Language Processing ({EMNLP})}.\hskip 1em plus 0.5em minus 0.4em\relax
  Association for Computational Linguistics, 2014, pp. 1724--1734. [Online].
  Available: \url{https://aclanthology.org/D14-1179/}
\BIBentrySTDinterwordspacing

\bibitem{em}
\BIBentryALTinterwordspacing
A.~P. Dempster, N.~M. Laird, and D.~B. Rubin, ``{Maximum Likelihood from
  Incomplete Data Via the EM Algorithm},'' \emph{Journal of the Royal
  Statistical Society: Series B (Methodological)}, vol.~39, no.~1, pp. 1--22,
  1977. [Online]. Available:
  \url{https://doi.org/10.1111/j.2517-6161.1977.tb01600.x}
\BIBentrySTDinterwordspacing

\bibitem{robotwin2}
\BIBentryALTinterwordspacing
T.~Chen \emph{et~al.}, ``{RoboTwin 2.0: A Scalable Data Generator and Benchmark
  with Strong Domain Randomization for Robust Bimanual Robotic Manipulation},''
  arXiv:2506.18088, 2025. [Online]. Available:
  \url{https://doi.org/10.48550/arXiv.2506.18088}
\BIBentrySTDinterwordspacing

\bibitem{robodojo}
------, ``Robodojo: A unified sim-and-real benchmark for comprehensive
  evaluation of generalist robot manipulation policies,'' \emph{arXiv preprint
  arXiv:2607.04434}, 2026.

\bibitem{qwen3vl}
\BIBentryALTinterwordspacing
S.~Bai \emph{et~al.}, ``{Qwen3-VL Technical Report},'' arXiv:2511.21631, 2025.
  [Online]. Available: \url{https://arxiv.org/abs/2511.21631}
\BIBentrySTDinterwordspacing

\bibitem{xvla}
\BIBentryALTinterwordspacing
J.~Zheng \emph{et~al.}, ``{X-VLA: Soft-Prompted Transformer as Scalable
  Cross-Embodiment Vision-Language-Action Model},'' arXiv:2510.10274, 2025.
  [Online]. Available: \url{https://arxiv.org/abs/2510.10274}
\BIBentrySTDinterwordspacing

\bibitem{pi05}
\BIBentryALTinterwordspacing
{Physical Intelligence} \emph{et~al.}, ``{$\pi_{0.5}$: a Vision-Language-Action
  Model with Open-World Generalization},'' arXiv:2504.16054, 2025. [Online].
  Available: \url{https://arxiv.org/abs/2504.16054}
\BIBentrySTDinterwordspacing

\bibitem{starvla}
\BIBentryALTinterwordspacing
{StarVLA Community}, ``{StarVLA: A Lego-like Codebase for
  Vision-Language-Action Model Developing},'' arXiv:2604.05014, 2026. [Online].
  Available: \url{https://arxiv.org/abs/2604.05014}
\BIBentrySTDinterwordspacing

\bibitem{oft}
\BIBentryALTinterwordspacing
M.~J. Kim, C.~Finn, and P.~Liang, ``{Fine-Tuning Vision-Language-Action Models:
  Optimizing Speed and Success},'' in \emph{Proceedings of Robotics: Science
  and Systems}, LosAngeles, CA, USA, June 2025. [Online]. Available:
  \url{https://doi.org/10.15607/RSS.2025.XXI.017}
\BIBentrySTDinterwordspacing

\bibitem{motus}
\BIBentryALTinterwordspacing
H.~Bi \emph{et~al.}, ``{Motus: A Unified Latent Action World Model},'' in
  \emph{Proceedings of the IEEE/CVF Conference on Computer Vision and Pattern
  Recognition (CVPR)}, 2026, pp. 35\,101--35\,113. [Online]. Available:
  \url{https://openaccess.thecvf.com/content/CVPR2026/html/Bi_Motus_A_Unified_Latent_Action_World_Model_CVPR_2026_paper.html}
\BIBentrySTDinterwordspacing

\bibitem{act}
\BIBentryALTinterwordspacing
T.~Z. Zhao, V.~Kumar, S.~Levine, and C.~Finn, ``{Learning Fine-Grained Bimanual
  Manipulation with Low-Cost Hardware},'' in \emph{Proceedings of Robotics:
  Science and Systems}, Daegu, Republic of Korea, 2023. [Online]. Available:
  \url{https://roboticsproceedings.org/rss19/p016.html}
\BIBentrySTDinterwordspacing

\bibitem{lda1b}
\BIBentryALTinterwordspacing
J.~Lyu \emph{et~al.}, ``{LDA-1B: Scaling Latent Dynamics Action Model via
  Universal Embodied Data Ingestion},'' arXiv:2602.12215, 2026. [Online].
  Available: \url{https://arxiv.org/abs/2602.12215}
\BIBentrySTDinterwordspacing

\bibitem{rdt1b}
\BIBentryALTinterwordspacing
S.~Liu \emph{et~al.}, ``{RDT-1B: a Diffusion Foundation Model for Bimanual
  Manipulation},'' in \emph{Proceedings of the International Conference on
  Learning Representations}, 2025. [Online]. Available:
  \url{https://proceedings.iclr.cc/paper_files/paper/2025/hash/49f80e4d2471ad4f2edf4f5f1ab62339-Abstract-Conference.html}
\BIBentrySTDinterwordspacing

\bibitem{vlact}
\BIBentryALTinterwordspacing
S.~Yang \emph{et~al.}, ``{Beyond Data Scaling: Representation-Centric Continued
  Pre-training for Vision-Language-Action Models},'' arXiv:2608.27550, 2026.
  [Online]. Available: \url{https://arxiv.org/abs/2608.27550}
\BIBentrySTDinterwordspacing

\bibitem{ahawam}
\BIBentryALTinterwordspacing
J.~Cai \emph{et~al.}, ``{AHA-WAM:Asynchronous Horizon-Adaptive World-Action
  Modeling with Observation-Guided Context Routing},'' arXiv:2606.09811, 2026.
  [Online]. Available: \url{https://arxiv.org/abs/2606.09811}
\BIBentrySTDinterwordspacing

\bibitem{fastwam}
\BIBentryALTinterwordspacing
T.~Yuan, Z.~Dong, Y.~Liu, and H.~Zhao, ``{Fast-WAM: Do World Action Models Need
  Test-time Future Imagination?}'' arXiv:2603.16666, 2026. [Online]. Available:
  \url{https://arxiv.org/abs/2603.16666}
\BIBentrySTDinterwordspacing

\bibitem{gigaworld}
\BIBentryALTinterwordspacing
A.~Ye \emph{et~al.}, ``{GigaWorld-Policy: An Efficient Action-Centered
  World--Action Model},'' arXiv:2603.17240, 2026. [Online]. Available:
  \url{https://arxiv.org/abs/2603.17240}
\BIBentrySTDinterwordspacing

\bibitem{diffusionpolicy}
\BIBentryALTinterwordspacing
C.~Chi \emph{et~al.}, ``{Diffusion Policy: Visuomotor Policy Learning via
  Action Diffusion},'' \emph{The International Journal of Robotics Research},
  vol.~44, no. 10-11, pp. 1684--1704, 2025. [Online]. Available:
  \url{https://doi.org/10.1177/02783649241273668}
\BIBentrySTDinterwordspacing

\bibitem{atomicvla}
\BIBentryALTinterwordspacing
L.~Zhang \emph{et~al.}, ``{AtomicVLA: Unlocking the Potential of Atomic Skill
  Learning in Robots},'' arXiv:2603.07648, 2026. [Online]. Available:
  \url{https://arxiv.org/abs/2603.07648}
\BIBentrySTDinterwordspacing

\bibitem{tsne}
\BIBentryALTinterwordspacing
L.~van~der Maaten and G.~Hinton, ``{Visualizing Data using {t-SNE}},''
  \emph{Journal of Machine Learning Research}, vol.~9, no.~86, pp. 2579--2605,
  2008. [Online]. Available:
  \url{https://www.jmlr.org/papers/v9/vandermaaten08a.html}
\BIBentrySTDinterwordspacing

\end{thebibliography}
\end{document}